\documentclass{nubo_latex}              

\IfPackageLoadedTF{stix}{}{\usepackage{amssymb}}   
\usepackage{mathtools}
\usepackage{amsthm}

\usepackage{graphicx}
\graphicspath{{content/figure/}{assets/}}

\usepackage{array}
\usepackage{booktabs}
\usepackage{colortbl}                 
\usepackage{tabularx}
\usepackage{multirow}
\usepackage{makecell}
\usepackage{enumitem}
\usepackage{xspace}

\usepackage{tikz}
\usetikzlibrary{arrows.meta,positioning,fit,backgrounds,calc,shapes.geometric}
\usepackage{pgfplots}
\pgfplotsset{compat=1.18}

\usepackage{listings}
\lstdefinestyle{nubocode}{
  basicstyle       = \codefont\small ,
  keywordstyle     = \color{nuboblue}\bfseries ,
  commentstyle     = \color{nuboteal}\itshape ,
  stringstyle      = \color{nubocotta} ,
  numberstyle      = \codefont\footnotesize\color{gray} ,
  showstringspaces = false ,
  breaklines       = true ,
  frame            = single ,
  rulecolor        = \color{gray!35} ,
  backgroundcolor  = \color{nubobg} ,
  framesep         = 6pt ,
  xleftmargin      = 14pt ,
  xrightmargin     = 4pt ,
  numbers          = left ,
  numbersep        = 9pt ,
  columns          = fullflexible ,
  keepspaces       = true ,
  aboveskip        = 0.8\baselineskip ,
  belowskip        = 0.5\baselineskip ,
}
\usepackage{csquotes}
\usepackage[
  backend = biber , style = authoryear , sorting = nyt ,
  natbib = true , maxcitenames = 2 , maxbibnames = 99 ,
  giveninits = false ,                 
  uniquename = false , uniquelist = false ,
  doi = false , isbn = false , eprint = false , url = true ,
]{biblatex}
\DeclareFieldFormat{citehyperref}{%
  \DeclareFieldAlias{bibhyperref}{noformat}%
  \bibhyperref{#1}}
\DeclareFieldFormat{textcitehyperref}{%
  \DeclareFieldAlias{bibhyperref}{noformat}%
  \bibhyperref{%
    #1%
    \ifbool{cbx:parens}{\bibcloseparen\global\boolfalse{cbx:parens}}{}}}
\savebibmacro{cite}
\savebibmacro{textcite}
\renewbibmacro*{cite}{%
  \printtext[citehyperref]{\restorebibmacro{cite}\usebibmacro{cite}}}
\renewbibmacro*{textcite}{%
  \printtext[textcitehyperref]{\restorebibmacro{textcite}\usebibmacro{textcite}}}

\DeclareFieldFormat{nbtitle}{\bfseries#1}        
\DeclareFieldFormat{journaltitle}{#1}            
\DeclareFieldFormat{booktitle}{#1}
\newbibmacro*{nb:key}{{\codefont\color{nuboteal}[\thefield{entrykey}]}}
\newbibmacro*{nb:title}{\printfield[nbtitle]{title}}
\newbibmacro*{nb:authors}{\printnames{author}}
\newtoggle{nbvfirst}
\newcommand{\nbvitem}[1]{%
  \iftoggle{nbvfirst}{\global\togglefalse{nbvfirst}}{\addcomma\space}#1%
}
\newbibmacro*{nb:venue}{%
  \global\toggletrue{nbvfirst}%
  \iffieldundef{journaltitle}{}{\nbvitem{{\color{nubocotta}\printfield{journaltitle}}}}%
  \iffieldundef{booktitle}{}{\nbvitem{{\color{nubocotta}\printfield{booktitle}}}}%
  \iflistundef{publisher}{}{\nbvitem{{\color{nubocotta}\printlist{publisher}}}}%
  \iffieldundef{volume}{}{%
    \nbvitem{\printfield{volume}%
      \iffieldundef{number}{}{\mkbibparens{\thefield{number}}}}}%
  \iffieldundef{pages}{}{\nbvitem{\printfield{pages}}}%
  \iffieldundef{year}{}{\nbvitem{\printfield{year}}}%
}
\newtoggle{nbshowkeys}

\newcommand{\nbentrydriver}{%
  \iftoggle{nbshowkeys}{\usebibmacro{nb:key}\newline}{}%
  \usebibmacro{nb:title}\newline
  \usebibmacro{nb:authors}\newline
  \usebibmacro{nb:venue}%
  \finentry
}
\DeclareBibliographyDriver{article}{\nbentrydriver}
\DeclareBibliographyDriver{inproceedings}{\nbentrydriver}
\DeclareBibliographyDriver{incollection}{\nbentrydriver}
\DeclareBibliographyDriver{book}{\nbentrydriver}
\DeclareBibliographyDriver{inbook}{\nbentrydriver}
\DeclareBibliographyDriver{misc}{\nbentrydriver}
\DeclareBibliographyDriver{online}{\nbentrydriver}
\DeclareBibliographyDriver{techreport}{\nbentrydriver}
\DeclareBibliographyDriver{phdthesis}{\nbentrydriver}
\DeclareBibliographyDriver{mastersthesis}{\nbentrydriver}
\DeclareBibliographyDriver{unpublished}{\nbentrydriver}

\providecommand{\codefont}{\ttfamily}     

\newcommand{\model}{OVGGT++\xspace}

\newcommand{\best}[1]{\cellcolor{green!40}#1}
\newcommand{\second}[1]{\cellcolor{green!15}#1}

\theoremstyle{plain}

\theoremstyle{definition}

\crefname{lstlisting}{Listing}{Listings}
\Crefname{lstlisting}{Listing}{Listings}

\title{\model{}: Stable KV-Cache Retention for Constant-Cost Streaming Visual Geometry}
\shorttitle{\model{}: Stable KV-Cache Retention}   
\shortauthors{S.-Y. Lu et al.}                      
\preprintnote{Preprint submitted to arXiv}

\author[1]{Si-Yu Lu}
\author[2]{Po-Ting Chen}
\authorbreak
\author[2]{Hui-Che Hsu}
\author[3]{Sin-Ye Jhong}
\author[2]{Shang-Lin Li}
\authorbreak
\author[1,4,5]{Wen-Huang Cheng}
\author[2]{Yung-Yao Chen}

\affiliation[1]{Department of Computer Science and Information Engineering, National Taiwan University}
\affiliation[2]{Department of Electronic and Computer Engineering, National Taiwan University of Science and Technology}
\affiliation[3]{Graduate Institute of Intelligent Manufacturing Technology, National Taiwan University of Science and Technology}
\affiliation[4]{NTU AI Center of Research Excellence (NTU AI-CoRE)}
\affiliation[5]{College of Engineering and Computer Science, VinUniversity}
\contribution{This is a preprint technical report.}

\projectpage{https://vaisr.github.io/projects/OVGGT-PP/}
\codeurl{https://github.com/VAISR/OVGGT-PP}
\metadata[Dataset]{\url{https://huggingface.co/datasets/VAISR/BLS-20K}}

\abstract{%
Reconstructing 3D geometry from streaming video requires continuous inference under bounded resources, yet recent geometric foundation models built on all-to-all attention are confined to short, offline sequences by their quadratic cost.
Meanwhile, causal-attention variants accumulate an ever-growing key-value cache that exhausts memory within a few hundred frames.
Token-level cache eviction bounds this cost, but as eviction proceeds, the retained history fragments token by token, and the model loses the stable, frame-coherent geometric references on which long-horizon prediction depends.
We present \model{}, a training-free streaming framework that bounds both memory and compute to a fixed budget regardless of sequence length by coupling two complementary retention mechanisms.
Self-Selective Token Caching scores each token by its FFN-residual magnitude and compresses the cache at the token level while remaining fully compatible with FlashAttention.
Frame-Coherent Retention Anchor preserves a small set of complete anchor frames, where the earliest frames stay pinned as a stable coordinate core while a few dynamic slots are re-selected for viewpoint coverage as the stream explores, keeping the anchored geometry stable without freezing.
To scale beyond bounded scenes to street-level trajectories, a long-horizon optimization backend stitches constant-cost chunk predictions via robust similarity alignment, loop closure, and decoupled seam smoothing.
To measure end-to-end inference stability over ultra-long horizons, we contribute BLS-20K, a benchmark evaluating sustained inference within bounded scenes.
Across indoor, outdoor, ultra-long, and driving benchmarks, \model{} processes arbitrarily long videos within a constant VRAM envelope while improving reconstruction accuracy over purely token-level eviction at equal total memory.
}

\begin{document}
\maketitle

\section{Introduction}
\label{sec:intro}

Recovering the three-dimensional structure of a scene from a stream of images underpins autonomous navigation, augmented reality, robotic manipulation, and large-scale digital-twin construction, and remains one of the defining problems of computer vision.
What makes it hard is that a 2D image stream constrains 3D structure only up to an ambiguity no single view can resolve; a usable reconstruction must be dense and metrically coherent, which is possible only by tying observations together across viewpoints.
The field long approached this by factorizing the problem into a chain of specialized stages, each solved in turn: keypoints are detected and matched~\citep{detone2018superpoint,sarlin2020superglue,lindenberger2023lightglue}, poses are estimated robustly, points are triangulated, and the whole configuration is refined by bundle adjustment~\citep{schoenberger2016sfm}.
Such modularity pays off when conditions are favourable, but it also makes the chain only as strong as its weakest link, since a mistake made early is never revisited later; textureless surfaces, repetitive structures, and wide baselines are the classic failure cases.

DUSt3R~\citep{wang2024dust3r} broke with that decomposition altogether and opened the era of geometric foundation models: one transformer, trained end-to-end, maps an image pair directly to dense 3D pointmaps, with neither known intrinsics nor an explicit matching stage.
Successors broadened the recipe to dense correspondence~\citep{leroy2024mast3r} and to dynamic content~\citep{zhang2024monst3r}, but none escaped the cost implied by reasoning two views at a time: $N$ views require $O(N^2)$ forward passes, whose outputs must then be reconciled by an expensive global alignment.
Letting every view attend to every other removes that alignment step~\citep{wang2025vggt,yang2025fast3r,tang2025mvdust3rplus}: VGGT~\citep{wang2025vggt}, for example, interleaves within-frame and across-frame attention so that cameras, depth, and point clouds all emerge from a single pass over the whole set.
The saving is real but bounded, because attention itself still scales quadratically: $80$\,GB of GPU memory is spent by roughly $300$ frames.
A deeper obstacle is structural, in that each call reprocesses the entire history from scratch, which leaves no room for inference that continues as frames arrive.
StreamVGGT~\citep{zhuo2026streamvggt} closes that gap by making attention causal in time, in the manner of autoregressive decoding: every frame is encoded once and its key-value pairs are kept for later frames to attend to.
What this buys in avoided recomputation it pays back in VRAM, since the cache never shrinks: after $100$ frames each layer already holds more than $10^5$ tokens, some ${\sim}10$\,GB of VRAM, and the cost of every subsequent step rises with everything seen before.
The long streams that make streaming worth doing are exactly the ones this precludes.

Bounding the KV cache to a fixed budget through token-level eviction is the natural remedy, and it does bound both memory and compute.
Prior work \citep{lu2026ovggt} paired token-level caching with Dynamic Anchor Protection (DAP), which shields a small subset of coordinate-critical tokens from eviction and improves depth consistency over extended trajectories.
Pushing the horizon further, however, brings a structural aspect of eviction to the fore: tokens are removed individually from the shared cache, so every historical frame is progressively thinned and the retained history gradually loses its frame-level coherence.
What the predictor then lacks is not capacity but reference: complete, frame-coherent observations against which new frames can be registered, kept stable over time rather than reshuffled at every step~\citep{xu2026framevggt}.
Controlled equal-memory comparisons support this view: protecting token subsets contributes little to overall reconstruction accuracy, whereas the composition and stability of the retained reference frames have a decisive effect (\cref{sec:ablation}).
Guided by these considerations, \model{} couples two complementary retention mechanisms.
Self-Selective Token Caching (SSTC) operates at the token level: it scores each token by its FFN-residual magnitude, a quantity already computed in the forward pass and fully compatible with FlashAttention \citep{dao2022flashattention,dao2024flashattention2}, and unifies current-frame activation with historical key-vector diversity.
Frame-Coherent Retention Anchor (FCRA) operates at the frame level: it reserves a zone of complete anchor frames in every layer's cache, summarizes each incoming frame by a normalized mean-key signature, and maintains the zone through three cooperating rules, which pin the temporally earliest anchors as a stable coordinate core, re-select a small number of dynamic slots by a greedy farthest-first coverage pass as the stream explores, and defer the newest frame from all competition for a short complete-frame window.
The anchor set thus spreads over the scene's appearance space while its core stays put, and both mechanisms remain training-free plug-ins for pretrained causal-attention models.

Two further requirements shape this work.
First, deployment increasingly targets street-level trajectories, kilometer-scale drives whose length far exceeds any bounded scene, where a strictly causal front-end, unable to revisit past predictions, accumulates drift that no per-frame cache management can undo.
We therefore equip \model{} with a long-horizon optimization backend that stitches the front-end's constant-cost chunk predictions into a globally consistent trajectory through robust similarity alignment, loop closure over a compact pose graph, and a decoupled seam-smoothing filter, restoring error correction while preserving $O(1)$ per-frame cost (\cref{sec:backend}).
Second, evaluating long-horizon stability requires a benchmark that isolates inference stability within a bounded scene over very long streams, rather than conflating it with unbounded spatial extent.
We contribute BLS-20K (\cref{sec:bls10k}), a benchmark of bounded long sequences, each exceeding $20{,}000$ frames.

In summary, our contributions are as follows.
\textbf{(1)}~We present \model{}, a training-free online streaming framework that performs 3D inference from arbitrarily long video under fixed memory and compute by coupling token-level Self-Selective Token Caching with frame-level Frame-Coherent Retention Anchor (\cref{sec:ssc,sec:fcra}).
\textbf{(2)}~We propose FCRA, a frame-coherent retention mechanism that couples a temporal anchor pin, dynamic coverage-driven anchor allocation, and recent-frame deferral, and we chart the static-to-dynamic design space with an interpolation study whose optimum is a budget-invariant number of dynamic slots.
\textbf{(3)}~We introduce the Long-Horizon Optimization Backend, which extends the constant-cost paradigm to street-scale scenes via chunk stitching, loop closure, and decoupled seam smoothing (\cref{sec:backend}).
\textbf{(4)}~We contribute BLS-20K, a benchmark of fifteen bounded long sequences over object-centric, indoor, and outdoor scenes, each exceeding $20{,}000$ frames, in which the camera revisits a fixed region rather than exploring, isolating long-horizon inference stability from spatial coverage.
\textbf{(5)}~Extensive indoor experiments show that \model{} sustains a constant resource envelope while improving reconstruction accuracy over purely token-level eviction.

\section{Related Work}
\label{sec:related}

\subsection{Classical Offline Reconstruction}
\label{sec:related:offline}

\paragraph{Structure from Motion.}
Given an unordered image collection, Structure-from-Motion (SfM) jointly solves for camera poses and a sparse point cloud, working from extracted features and the correspondences matched between image pairs.
Incremental reconstruction is still dominated in practice by COLMAP~\citep{schoenberger2016sfm,schoenberger2016mvs}; robustness and speed have since been pushed by learned matching front-ends~\citep{detone2018superpoint,sarlin2020superglue,lindenberger2023lightglue} and by global formulations~\citep{pan2024glomap}, and making the entire pipeline differentiable~\citep{wang2024vggsfm} brings reconstruction itself into the learned regime.
Still, the reliance on explicit correspondence and iterative optimization fundamentally caps throughput, making SfM difficult to deploy in real-time streaming and inherently unable to produce dense reconstructions.

\paragraph{Multi-View Stereo.}
Multi-View Stereo (MVS) takes over where SfM stops, turning a sparse point set into a complete surface.
PMVS~\citep{furukawa2010pmvs} represents the classical, patch-matching branch; the learned branch~\citep{yao2018mvsnet,gu2020cascade,wang2021patchmatchnet} has steadily swapped hand-designed stages for differentiable cost volumes.
Both branches, however, take calibration and poses as given and run as a batch process, which rules out reconstruction from uncalibrated video as it arrives.

\subsection{Classical Realtime Geometry}
\label{sec:related:realtime}

\paragraph{Visual and Visual-Inertial Odometry.}
Odometry systems estimate incremental camera motion online from a running window of observations.
Visual-inertial estimators such as VINS-Mono \citep{qin2018vinsmono} and its multi-sensor extension~\citep{qin2019vinsfusion} tightly fuse IMU and visual measurements for robust, low-latency tracking, while learning-based visual odometry (DROID-SLAM~\citep{teed2021droidslam}, DPVO \citep{teed2023dpvo}, and DPV-SLAM~\citep{lipson2024dpvslam}) achieves strong accuracy through differentiable dense or patch-based bundle adjustment.
These methods track motion reliably but produce only sparse or semi-dense structure and depend on carefully engineered optimization back-ends.

\paragraph{Simultaneous Localization and Mapping.}
SLAM solves for trajectory and structure at once, and does so online.
The feature-based lineage, represented by ORB-SLAM~\citep{mur2015orbslam,mur2017orbslam2,campos2021orbslam3}, follows sparse landmarks and restores global consistency whenever a loop is detected.
Whether hand-designed or learned, such systems return maps that are sparse or at best semi-dense, and they remain assemblies of separately tuned stages, which leaves them without end-to-end optimization and narrows how far they transfer.

\paragraph{Real-time and Neural Dense SLAM.}
A complementary line seeks dense, continuously refined maps. iMAP \citep{sucar2021imap} and NICE-SLAM~\citep{zhu2022niceslam} fit an implicit neural field online, and Point-SLAM~\citep{sandstrom2023pointslam} anchors neural features to a growing point cloud, achieving dense reconstruction from RGB-D streams.
Yet these systems rely on per-scene test-time optimization and depth supervision, which limits their generalization and throughput relative to feed-forward predictors.

\subsection{Geometric Foundation Models}
\label{sec:related:foundation}

Large-scale pretraining on Vision Transformer backbones has produced a different kind of system, in which pose, depth, and dense structure are no longer separate problems but joint outputs of one feed-forward model.
What distinguishes these models from one another is mainly how they fuse evidence across views.

\paragraph{Two-View Prediction Followed by Global Alignment.}
The paradigm starts with DUSt3R~\citep{wang2024dust3r}, whose siamese ViT predicts a per-pixel 3D pointmap for an image pair and needs no intrinsics to do so.
A dense feature head in MASt3R~\citep{leroy2024mast3r} grounds correspondence in 3D, and later variants reach dynamic content~\citep{zhang2024monst3r}, real-time dense SLAM~\citep{murai2024mast3rslam}, and symmetrized view handling~\citep{cabon2025must3r}.
Every member of this family inherits the same arithmetic, though: $N$ views cost $O(N^2)$ pair predictions plus a global alignment~\citep{wang2024dust3r,leroy2024mast3r} to merge them, which is prohibitive once sequences grow long.

\paragraph{Offline All-to-All Attention.}
VGGT~\citep{wang2025vggt} removes the pairwise bottleneck by alternating spatial self-attention inside each frame with attention across all frames, so that cameras, depth, and point clouds come out of one pass; Fast3R~\citep{yang2025fast3r} pushes a comparable design past $1{,}000$ images with FlashAttention and tensor parallelism.
Quality is excellent, but global attention costs memory quadratic in the number of views, which keeps these models in the offline, batch setting.

\paragraph{Streaming Methods for Continuous Inference.}
Spann3R~\citep{wang2024spann3r} was an early attempt to reconcile the two, carrying pairwise prediction into sequential operation by attaching an external spatial memory.
CUT3R~\citep{wang2025cut3r} achieves constant-resource inference via a fixed-size recurrent state, its follow-up TTT3R \citep{chen2025ttt3r} stabilizes long-sequence accuracy, and Point3R \citep{wu2025point3r} uses spatial pointer memory with hierarchical positional embeddings; these remain constrained in capacity for long-range dependencies.
Capitalizing on VGGT's accuracy, StreamVGGT~\citep{zhuo2026streamvggt} converts its bidirectional attention into temporal causal attention with a KV cache, preserving much of the all-to-all capacity while enabling single-pass streaming, but its linearly growing cache eventually exceeds GPU capacity.
Recent works mitigate unbounded cache growth: Evict3R~\citep{mahdi2025evict3r} evicts tokens by retention ratio and InfiniteVGGT~\citep{yuan2026infinitevggt} maintains a fixed budget, yet both still face imprecise resource control or degraded long-sequence accuracy.
FrameVGGT~\citep{xu2026framevggt} likewise builds on StreamVGGT and organizes its bounded memory into frame-wise units, each pairing a compact key-space prototype with a sparse anchor tier for persistent long-range references.
The front-end of \model{} operates in this per-frame streaming regime and bounds its cache with a hybrid retention scheme, coupling token-level fixed-budget eviction with the retention of complete anchor frames, maintained training-free by pinning the earliest anchors while a few dynamic slots follow a greedy farthest-first coverage criterion over frame signatures.

\paragraph{Chunk-wise Continuous Inference.}
For kilometer-scale sequences, a separate line of work processes the stream chunk by chunk rather than frame by frame.
VGGT-Long~\citep{deng2026vggtlong} partitions long driving videos into overlapping chunks, reconstructs each chunk with an offline all-to-all backbone, and stitches the results through similarity alignment and loop closure, and DA3-Streaming \citep{lin2025depthanything3} applies an analogous chunked scheme to a large depth-foundation backbone.
Because inference on a chunk can begin only after all of its frames have arrived, these systems provide continuous but not instantaneous predictions, and their accuracy rests on heavyweight backbones.
The long-horizon optimization backend of \model{} adopts the same chunk-level stitching perspective for street-scale consistency, but wraps a constant-cost streaming front-end whose per-frame predictions remain available as the stream arrives.

\section{Preliminary}
\label{sec:prelim}

\subsection{Problem Definition}
\label{sec:prelim:problem}

Streaming 3D reconstruction processes a video as an online sequence of frames $\mathcal{I}=\{I_t\}_{t\ge 1}$: as each frame $I_t$ arrives, the model observes only the current and past frames and must immediately produce the geometry of $I_t$, before $I_{t+1}$ arrives.
Concretely, for each frame we predict its camera parameters $\mathbf{g}_t \in \mathbb{R}^{9}$, a dense depth map $\mathbf{D}_t \in \mathbb{R}^{H \times W}$, and a 3D pointmap $\mathbf{P}_t \in \mathbb{R}^{H \times W \times 3}$ expressed in a single world frame anchored at $t{=}1$.
Unlike offline reconstruction, which may attend to the entire sequence at once, streaming inference must be causal and must run under bounded resources: to support arbitrarily long videos, both the per-step compute and the resident memory should stay constant with respect to the number of processed frames.

\subsection{Bottlenecks of Streaming Visual Geometry Models}
\label{sec:prelim:bottleneck}

StreamVGGT~\citep{zhuo2026streamvggt} converts the offline all-to-all attention of VGGT~\citep{wang2025vggt} into a causal streaming pipeline.
Each input frame $I_t$ is encoded by a frozen DINOv2~\citep{oquab2024dinov2} backbone into $N_p = \bigl\lfloor \tfrac{H}{p} \bigr\rfloor \times \bigl\lfloor \tfrac{W}{p} \bigr\rfloor$ patch tokens, concatenated with one camera token $\mathbf{z}_{\mathrm{cam}} \in \mathbb{R}^{C}$ and four register tokens $\mathbf{z}_{\mathrm{reg}} \in \mathbb{R}^{4 \times C}$ (collectively referred to as aux tokens), giving a per-frame sequence of $M = 1 + 4 + N_p$ tokens.
These tokens pass through $L{=}24$ alternating attention blocks, each an intra-frame spatial self-attention $\mathrm{SA}^{(l)}$ followed by a cross-frame temporal causal attention $\mathrm{CA}^{(l)}$ that queries the KV cache $\mathcal{C}_{t}$, and are decoded by camera, depth, and point heads:
\begin{equation}
  (\mathbf{g}_t,\, \mathbf{D}_t,\, \mathbf{P}_t)
  = \Phi\!\Bigl(
      \bigl[\mathrm{CA}^{(l)}\!\bigl(
        \mathrm{SA}^{(l)}(\cdot),\;
        \mathcal{C}_{t}^{(l)}
      \bigr)\bigr]_{l=0}^{L-1}
    \Bigr),
\end{equation}
where $\Phi$ subsumes the three prediction heads.
The KV cache grows by $M$ entries per layer per frame,
\begin{equation}
  \mathcal{C}_t^{(l)}
  = \bigl[\,\mathcal{C}_{t-1}^{(l)};\;
      (\mathbf{K}_t^{(l)},\, \mathbf{V}_t^{(l)})\,\bigr],
  \quad l = 0, \ldots, L{-}1,
\end{equation}
so that after $T$ frames the footprint is $\mathrm{Mem}(\mathcal{C}_T) = 2 \cdot L \cdot T \cdot M \cdot N_h \cdot d$, where $N_h$ and $d$ are the head count and per-head dimension.
At $518{\times}392$ resolution ($M{=}1{,}041$), merely $100$ frames already consume ${\sim}10$\,GB of VRAM.
This linear growth imposes two bottlenecks: (i)~VRAM exhaustion caps the maximum sequence length, and (ii)~the per-step attention cost $O(M \cdot |\mathcal{C}_t^{(l)}|)$ increases with $t$, degrading throughput over time.

\model{} removes both bottlenecks by bounding the cache to a fixed budget $B$, which reduces the per-step cost to $O(M \cdot B)$, constant with respect to sequence length, thereby achieving $O(1)$ per-step inference and storage overhead.
The budget is shared between a frame-level anchor zone, which keeps a few complete reference frames intact, and a token-level candidate zone, which is continuously compressed; the next section details how the two zones are maintained while preserving reconstruction quality.

\begin{figure}[t]
    \centering
    \includegraphics[width=0.98\linewidth,keepaspectratio]{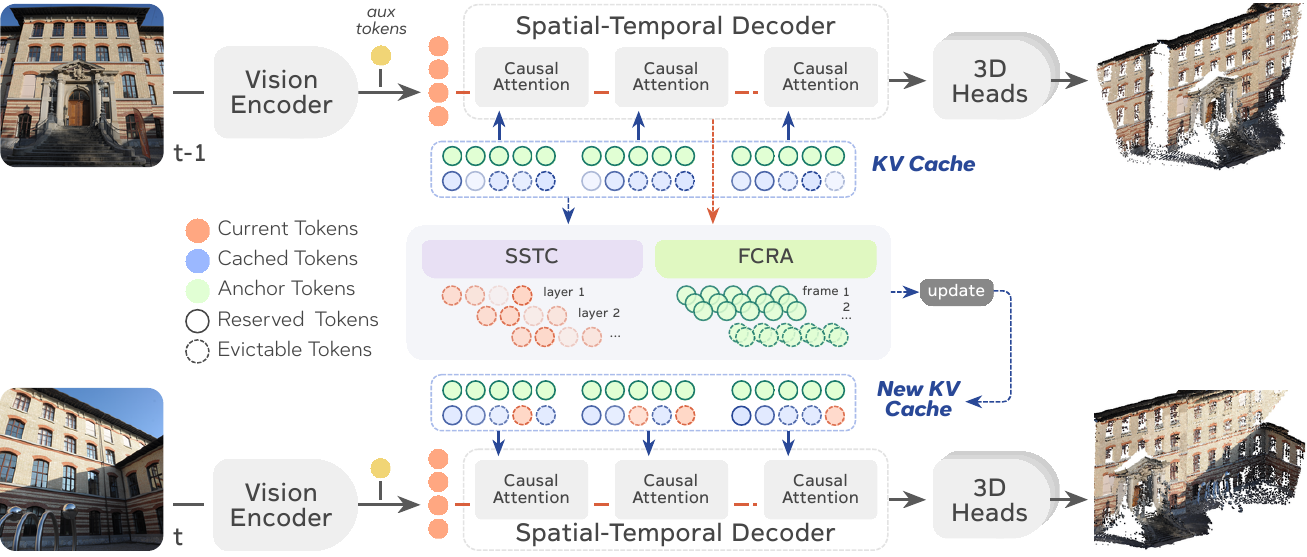}
    \caption{\textbf{Overview of the \model{} front-end.} At each step the input frame is tokenized and processed by a spatial-temporal decoder that attends to a bounded KV cache organized into two zones: a candidate zone managed by Self-Selective Token Caching, which scores each token's geometric salience and evicts low-scoring tokens to hold a fixed budget, and an anchor zone in which the Frame-Coherent Retention Anchor preserves a small set of complete frames as long-range geometric references, the earliest of them pinned while a few dynamic slots follow viewpoint coverage and the newest frame stays complete for a short deferral window.}
    \label{fig:pipeline}
\end{figure}

\section{Method}
\label{sec:method}

\subsection{Overview}
\label{sec:overview}

\model{} performs geometric inference from arbitrarily long video under a fixed resource budget through a two-tier design: a constant-cost streaming front-end and a long-horizon optimization backend.
The front-end, illustrated in \cref{fig:pipeline}, builds on the causal StreamVGGT pipeline reviewed in \cref{sec:prelim}: each frame is encoded into a fixed block of $M$ tokens and decoded, through the $L$ alternating spatial and temporal-causal attention blocks, into per-frame camera, depth, and point predictions.
To keep both the per-step attention cost and the storage constant regardless of sequence length, the front-end holds the KV cache of every temporal-causal layer at a fixed budget, organized into two zones.
A frame-level anchor zone stores a small number of complete frames (the first frame permanently among them) that serve as stable long-range geometric references; it is maintained by the Frame-Coherent Retention Anchor mechanism (FCRA, \cref{sec:fcra}), which pins the earliest anchors as a stable coordinate core, re-selects the remaining slots for viewpoint coverage as the stream explores, and grants the newest frame a short complete-frame deferral before it enters any competition.
The remaining capacity forms a token-level candidate zone, compressed continuously by Self-Selective Token Caching (SSTC, \cref{sec:ssc}), which derives token importance entirely from quantities already produced in the forward pass so that the model stays compatible with FlashAttention~\citep{dao2022flashattention,dao2024flashattention2}.
Both mechanisms are training-free, require no architectural modification, and act as a plug-in for pretrained causal-attention models.
On top of the front-end, the Long-Horizon Optimization Backend (LHOB, \cref{sec:backend}) stitches the constant-cost chunk predictions into a globally consistent trajectory for street-scale scenes, correcting the drift that a strictly causal front-end cannot revisit.

\subsection{Self-Selective Token Caching (SSTC)}
\label{sec:ssc}

\begin{figure}[t]
    \centering
    \includegraphics[width=0.75\linewidth]{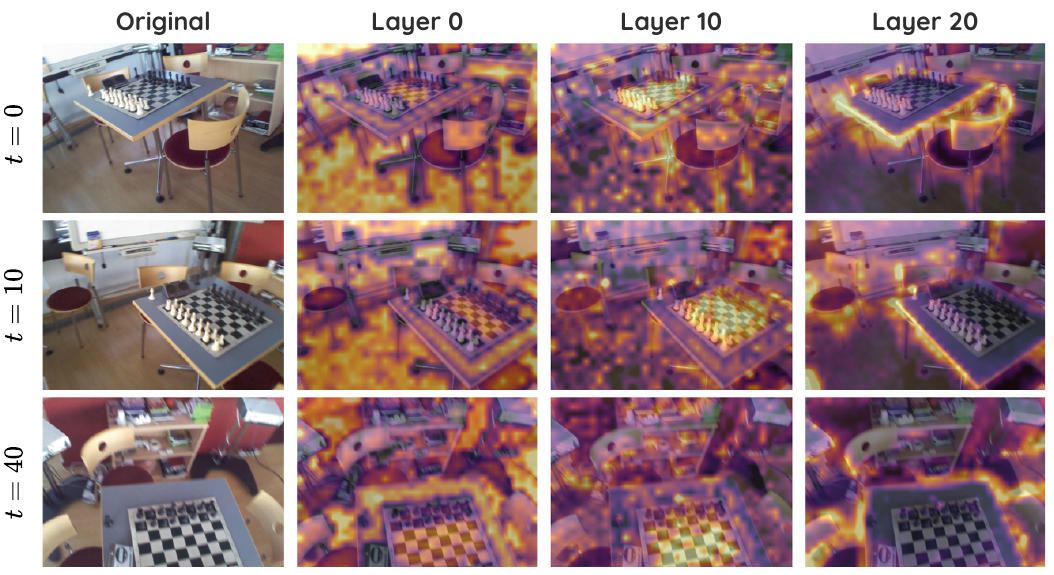}
    \caption{\textbf{Per-token FFN activation scores} across layers, progressing from high-frequency textures (shallow) to geometric structures (mid) to semantic boundaries (deep).}
  \label{fig:ffnvalue}
\end{figure}

Maintaining a fixed-size cache requires deciding which tokens to retain.
Attention-map selection is the intuitive criterion, yet modern pipelines rely on FlashAttention~\citep{dao2022flashattention,dao2024flashattention2}, which never materializes the full attention matrix and thus cannot expose per-token attention weights without sacrificing efficiency.
Token-compression techniques from large language models~\citep{feng2024adakv,choi2025repshift} offer a starting point, but geometric patch tokens carry different semantics: they undergo spatially structured nonlinear transformations that progressively encode texture, geometry, and semantic boundaries across layers (\cref{fig:ffnvalue}).
We therefore derive importance entirely from quantities already computed in the forward pass.

\paragraph{Activation Value Rating.}
While FlashAttention precludes access to attention weights, the feed-forward network (FFN) within each block operates independently of the attention kernel.
In the Pre-LN formulation,
\begin{align}
  \mathbf{h}^{(l)}
    &= \mathbf{x}^{(l-1)}
       + \mathrm{MHA}\!\bigl(\mathrm{LN}(\mathbf{x}^{(l-1)})\bigr), \\
  \mathbf{x}^{(l)}
    &= \mathbf{h}^{(l)}
       + \lambda_2^{(l)}\cdot
         \mathrm{FFN}\!\bigl(\mathrm{LN}(\mathbf{h}^{(l)})\bigr),
\end{align}
where $\lambda_2^{(l)}$ is the LayerScale~\citep{touvron2021layerscale} coefficient.
The FFN residual applies a token-wise nonlinear transformation that amplifies salient representations, so its magnitude reflects how strongly each token is activated.
We define the activation score of the $i$-th token at layer $l$ as
\begin{equation}
  s_i^{(l)}
  = \bigl\|\,\lambda_2^{(l)}\cdot
      \mathrm{FFN}\!\bigl(\mathrm{LN}(\mathbf{h}_i^{(l)})\bigr)
    \,\bigr\|_2 .
  \label{eq:avr}
\end{equation}
As visualized in \cref{fig:ffnvalue}, shallow layers score textured regions highly, intermediate layers highlight geometrically informative patches, and deep layers concentrate on semantic boundaries, mirroring the coarse-to-fine hierarchy of vision transformers.
Since the FFN residual is already computed during the forward pass, this scoring incurs zero additional memory or computation and stays fully compatible with FlashAttention.
Empirically, FFN-residual scoring tracks the FlashAttention-incompatible attention oracle and clearly outperforms random and query-key alternatives (\cref{tab:abl_scoring}).

\begin{figure}[t]
  \centering
  \includegraphics[width=0.8\linewidth]{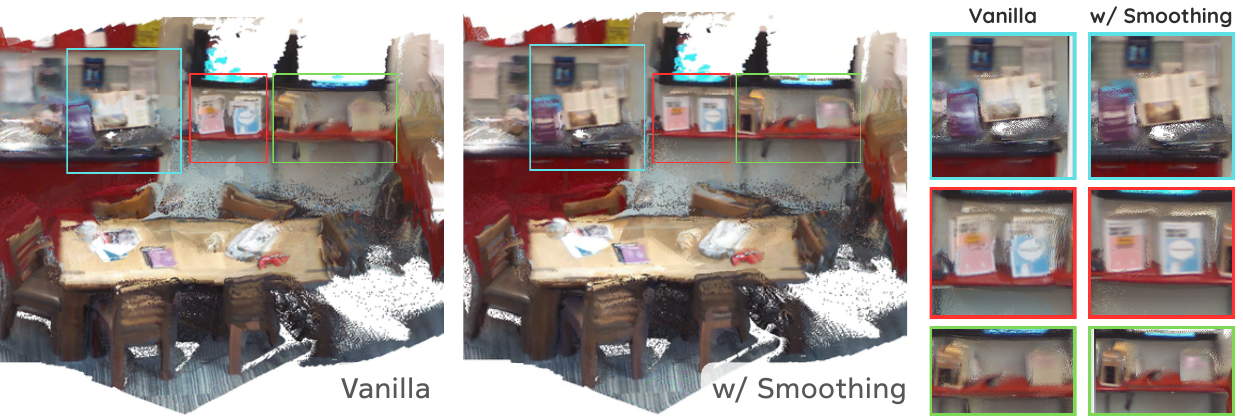}
  \caption{\textbf{Activation smoothing} improves reconstruction quality over vanilla token retention by encouraging spatially coherent token groups.}
  \label{fig:smoothing}
\end{figure}

\paragraph{Activation Smoothing.}
Selecting tokens by raw scores tends to produce spatially fragmented retention, introducing discontinuous references that degrade reconstruction sharpness (\cref{fig:smoothing}).
Unlike language tokens, geometric patch tokens possess a 2D spatial structure: neighboring patches observe overlapping scene regions and share local geometric context.
We therefore apply Gaussian smoothing to the 2D activation map $\mathbf{S}\in\mathbb{R}^{H_p\times W_p}$,
\begin{equation}
  \tilde{\mathbf{S}}
  = \alpha\cdot(\mathbf{G}*\mathbf{S})
    + (1-\alpha)\cdot\mathbf{S},
  \label{eq:smooth}
\end{equation}
where $\mathbf{G}$ is a Gaussian kernel and $\alpha$ controls the smoothing strength.
This encourages spatially coherent token groups to be retained, preserving the local continuity that depth and point-cloud heads rely upon.
Aux tokens are excluded from smoothing and keep their original scores.

\paragraph{KV Cache Compression.}
Given per-token scores, we compress each layer's candidate zone to its budget; we omit the layer index below.
The anchor zone $\mathcal{P}$, the tokens of the complete frames retained by FCRA (\cref{sec:fcra}), is exempt from eviction, as is the short deferred tail of the newest frames (\cref{sec:fcra}); SSTC operates only on the evictable candidate set $\mathcal{U}=\mathcal{U}_{\mathrm{hist}}\cup\mathcal{U}_{\mathrm{new}}$.
Since only current-frame tokens pass through the FFN, historical tokens lack up-to-date activation scores, so we adopt a dual-metric scheme.
Following \citet{yuan2026infinitevggt}, each historical token in $\mathcal{U}_{\mathrm{hist}}$ receives a diversity score $d_i=1-\cos(\mathbf{k}_i,\bar{\mathbf{k}})$, where $\bar{\mathbf{k}}$ is the centroid key vector; current-frame tokens in $\mathcal{U}_{\mathrm{new}}$ use the activation score $s_i$.
After independent min-max normalization ($\hat{d}_i,\hat{s}_i\in[0,1]$), a priority coefficient $\beta\in[0,1]$ balances the two sources,
\begin{equation}
  r_i =
  \begin{cases}
    (1-\beta)\cdot\hat{d}_i, & i\in\mathcal{U}_{\mathrm{hist}}, \\[3pt]
    \beta\cdot\hat{s}_i,      & i\in\mathcal{U}_{\mathrm{new}},
  \end{cases}
  \label{eq:hybrid}
\end{equation}
and we retain the highest-scoring tokens up to the per-layer candidate budget,
\begin{equation}
  \tilde{\mathcal{C}}_t
  = \mathcal{P}\cup
    \mathrm{Top\text{-}k}\!\Bigl(
      \mathcal{U},\;
      \tfrac{B_{\mathrm{SSTC}}}{L}
    \Bigr),
  \label{eq:topk}
\end{equation}
where $B_{\mathrm{SSTC}}$ is the total candidate budget.
Candidate capacity is allocated uniformly across layers: every layer receives the same $\tfrac{B_{\mathrm{SSTC}}}{L}$ tokens on top of its anchor zone.
Prior work~\citep{lu2026ovggt} distributed the budget in proportion to each layer's token diversity; with a frame-level anchor zone in place, uniform allocation is the safer choice, since adaptive allocation could compress the budget of a homogeneous layer below the size of its own anchor zone and break the invariant that anchor frames are retained in full.

\paragraph{Camera-head cache management.}
While the primary bottleneck lies in the aggregator's KV cache, the camera prediction head maintains its own cache that stores one token per frame.
Although the per-frame overhead is minimal (a single token versus $M$ in the aggregator), this cache still grows linearly with sequence length and would eventually violate the constant-cost property.
We therefore extend the same retention framework to the camera head under a separate, proportionally small budget: when FCRA admits a frame into the anchor zone or removes it (\cref{sec:fcra}), the corresponding camera token is protected or released in step, and eviction among the remaining camera tokens follows the same scoring scheme.
Spatial smoothing is inapplicable to a single token per frame and is omitted.
This synchronized management keeps both the aggregator and the camera head within bounded memory, achieving truly constant-cost inference across the entire pipeline.

\subsection{Frame-Coherent Retention Anchor (FCRA)}
\label{sec:fcra}

Token-level eviction bounds the cache, but compression gradually erodes the frame-level structure of the retained history: every historical frame is thinned token by token, so no past frame survives as a complete, spatially coherent observation, and cross-frame attention loses the intact geometric references it needs to keep predictions in a consistent world frame.
Moreover, which frames remain well represented keeps shifting as scores fluctuate, and this churn is itself harmful: re-selecting the reference frames at random on every step collapses accuracy by a factor of three to six (\cref{tab:abl_component}), while even coverage-driven re-selection of the full set trails a configuration that keeps part of it fixed (\cref{tab:abl_pin}).
Prior work~\citep{lu2026ovggt} approached the reference problem with Dynamic Anchor Protection (DAP), which shields a small subset of tokens from selected past frames and primarily benefits depth consistency over long ranges; the protected frames, however, remain partial.
Considering that what cross-frame attention requires is references that are both complete and stable, the Frame-Coherent Retention Anchor (FCRA) withholds a small number of frames from token-level eviction entirely, keeping them complete, and governs this anchor set through three cooperating mechanisms whose design our ablations motivate individually: a Temporal Anchor Pin that freezes the earliest anchors as the coordinate core, a Dynamic Anchor Allocation that re-selects the few remaining slots for viewpoint coverage, and a Recent-Anchor Deferral that keeps the newest observation complete for a short grace window.
Anchor frames sit at the front of each layer's cache in temporal order, followed by the SSTC candidate zone.

\paragraph{Frame signature.}
When frame $t$ arrives, we summarize it, independently in every temporal-causal layer, by the mean of its post-RoPE key vectors over all $N_h$ heads and all $M$ tokens, normalized to the unit sphere,
\begin{equation}
  \mathbf{s}_t
    = \frac{\bar{\mathbf{k}}_t}{\lVert\bar{\mathbf{k}}_t\rVert_2},
  \qquad
  \bar{\mathbf{k}}_t
    = \frac{1}{N_h M}\sum_{h=1}^{N_h}\sum_{i=1}^{M}\mathbf{k}_{t,h,i}.
  \label{eq:fcra_sig}
\end{equation}
The signature is computed once, in full precision, at arrival and cached for the lifetime of the sequence; it is never recomputed from the cache, whose fragmented contents would bias it.

\paragraph{Bootstrap selection.}
Anchors are first chosen at the moment the cache reaches its budget (the first eviction event), when every frame observed so far still resides in the cache in complete form.
This timing admits a one-shot selection over the full prefix rather than an incrementally filled set that would be biased toward early frames.
With the first frame fixed as the seed (it defines the world coordinate frame and is never evicted), we greedily add the frame whose minimum cosine distance to the already selected set is largest, repeating until $A$ anchor frames are chosen.
This farthest-first traversal spreads the anchor set over the most dissimilar viewpoints observed so far.

\paragraph{Temporal Anchor Pin (TAP).}
After bootstrap, the anchor set must be maintained as the stream evolves, and the central design question is how much of it should be allowed to move.
The temporal anchor pin freezes the $K$ temporally earliest anchors, the first frame among them, so that only the remaining $D=A-K$ slots ever change.
Pinning the earliest frames rather than an arbitrary subset follows from the world coordinate frame being fixed at $t{=}1$: the early cluster of complete frames carries the coordinate system against which every later prediction is registered, and re-selecting exactly those references is what destabilizes long-horizon geometry.
Our interpolation study, which sweeps $K$ from the fully dynamic limit ($K{=}1$, every slot re-selectable) to the fully static one ($K{=}A$), shows that neither extreme is optimal and that the quantity preserved across budgets is the number of dynamic slots rather than the pinned fraction: about four dynamic slots are best at both 200K and 600K total budget (\cref{tab:abl_pin}).
We therefore set $K=\max(1,\,A-4)$ by default.

\paragraph{Dynamic Anchor Allocation (DAA).}
The $D$ unpinned slots track the viewpoints that the stream is currently exploring.
Whenever a frame leaves the deferral window described below, it becomes a candidate for the anchor set, and DAA re-runs the farthest-first traversal of the bootstrap over the union of the current anchors and the candidate, seeded with the $K$ pinned anchors: starting from the pinned set $\mathcal{S}$, it repeatedly commits
\begin{equation}
  \mathcal{S}\leftarrow\mathcal{S}\cup
  \Bigl\{\arg\max_{c\,\notin\,\mathcal{S}}\;
    \min_{r\,\in\,\mathcal{S}}
    \bigl(1-\mathbf{s}_c^{\top}\mathbf{s}_r\bigr)\Bigr\}
  \label{eq:fcra_daa}
\end{equation}
until $A$ frames are selected.
Whichever frame the traversal leaves out is removed: when the candidate itself is left out it simply retires into token-level competition, while a displaced anchor is dropped from the cache altogether.
Dropping rather than demoting displaced anchors matters, because a demoted anchor re-enters the candidate zone as a large block of coherent, high-scoring tokens which crowds out the token-level diversity that the zone exists to preserve (\cref{tab:abl_component}).
A more conservative rule that admits an exchange only when it strictly improves the dispersion of the set sounds appealing, yet on real streams such a gate essentially never fires and the anchor set silently degenerates to the static earliest frames; committing the coverage-optimal selection at every retirement keeps the dynamic slots genuinely dynamic, while the pin bounds the churn this introduces.

\paragraph{Recent-Anchor Deferral (RAD).}
FCRA deliberately reserves no permanent anchor slot for the most recent frame.
Current-frame tokens enter the cache with fresh activation scores, so SSTC already biases retention toward the newest observations, and forcing the latest frame into the anchor zone would displace an anchor on every step and turn the protected zone into a rolling window, exactly the churn that the pin exists to prevent.
What the newest frame does receive is a deferral: it stays complete inside a short exempt tail window (one frame wide by default) and joins neither anchor competition nor token-level eviction until it leaves the window, at which point it becomes the DAA candidate described above.
The deferral guarantees that the immediately preceding observation, which the current frame overlaps most, is always available intact; removing it degrades accuracy by roughly a factor of two on real handheld video, whereas smooth synthetic trajectories, whose consecutive frames are nearly redundant, do not need it (\cref{tab:abl_component}).

\paragraph{Budget.}
The anchor and candidate zones are provisioned by two global budgets, $B_{\mathrm{FCRA}}$ and $B_{\mathrm{SSTC}}$, split uniformly across the $L$ temporal-causal layers.
Each layer holds
\begin{equation}
  A = \Bigl\lfloor \frac{B_{\mathrm{FCRA}}}{L\,M} \Bigr\rfloor
  \label{eq:fcra_budget}
\end{equation}
complete anchor frames (the anchor count thus adapts automatically to the input resolution through $M$), plus a candidate zone of $\tfrac{B_{\mathrm{SSTC}}}{L}$ tokens, for a per-layer cache of $A\,M + \tfrac{B_{\mathrm{SSTC}}}{L}$ entries.
When the total layer budget is tight, the anchor count additionally yields to the deferral window, $A\leftarrow\min\bigl(A,\;\lfloor C/M\rfloor - T\bigr)$ with $C$ the per-layer cache capacity and $T$ the tail width, which preserves the invariant that the deferred frames stay complete even at small budgets.

FCRA and SSTC are complementary: the anchor zone supplies stable, complete long-range references, while the candidate zone preserves token-level diversity across the remaining history.
In our ablations the anchor zone chiefly drives reconstruction accuracy on real handheld video while token-level selection preserves completeness, and sweeping the split over a full budget-ratio grid places the best balance near a three-to-one ratio between $B_{\mathrm{FCRA}}$ and $B_{\mathrm{SSTC}}$ (\cref{tab:abl_component,tab:abl_ratio}).
We adopt the three-to-one split as the default configuration (\cref{sec:exp}).

\subsection{Long-Horizon Optimization Backend (LHOB)}
\label{sec:backend}

\begin{figure}[t]
  \centering
  \includegraphics[width=0.98\linewidth]{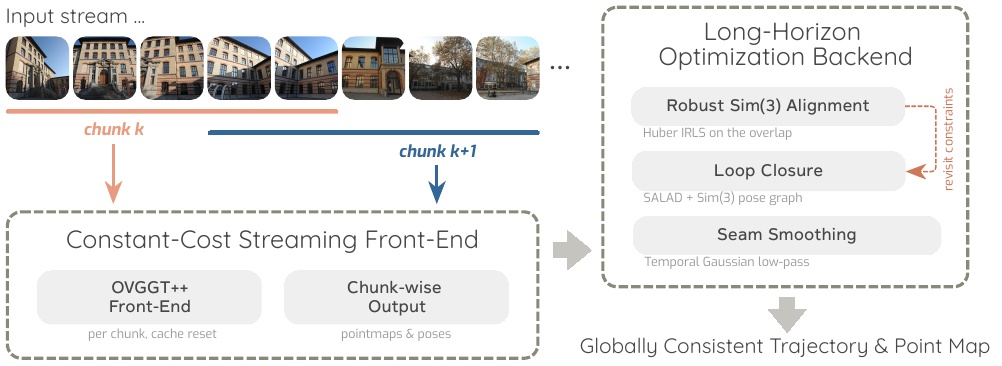}
  \caption{\textbf{The Long-Horizon Optimization Backend (LHOB).}
  The stream is partitioned into fixed-length overlapping chunks, each processed by one constant-cost \model{} forward pass with a reset KV cache.
  The backend then aligns consecutive chunks with a robust similarity fit whose scale and rigid components are composed separately, closes loops detected by SALAD through a $\mathrm{Sim}(3)$ pose graph over the chunk transforms, and removes the remaining per-seam pose discontinuities with decoupled temporal Gaussian smoothing, yielding a globally consistent trajectory and point map at $O(1)$ per-frame cost.}
  \label{fig:lh_pipeline}
\end{figure}

The front-end bounds memory and compute, but as a strictly causal single-pass model it cannot revisit past predictions, so small per-frame errors accumulate monotonically over kilometer-scale drives.
LHOB wraps the frozen constant-cost front-end and stitches its chunk-wise predictions into a globally consistent trajectory, restoring the error-correction capacity that causal streaming lacks while preserving the $O(1)$ per-frame cost.
\Cref{fig:lh_pipeline} gives the overall picture.

\paragraph{Chunked streaming inference.}
The backend partitions the unbounded stream into fixed-length windows, consecutive windows sharing a constant overlap.
Each window is processed by a single \model{} forward pass with a reset KV cache, so the front-end sees only a bounded context per chunk and its per-frame cost remains constant regardless of total stream length.
The overlap provides the shared observations needed to place successive chunks in a common frame.

\paragraph{Overlap-based robust similarity alignment.}
Consecutive chunks predict geometry in their own local coordinate frames.
We estimate the relative similarity transform $\mathbf{S}_{k}\in\mathrm{Sim}(3)$ between chunk $k$ and its predecessor from the dense world points of their overlapping frames, solved by iteratively reweighted least squares with Huber weighting on top of a closed-form Umeyama fit, which suppresses the influence of inconsistent points from dynamic objects and mismatched depth.
To prevent scale drift from compounding across many seams, we decompose the transform into a scale factor and an $\mathrm{SE}(3)$ component and constrain the scale, which keeps the accumulated trajectory metrically stable over long sequences.

\paragraph{Loop closure and pose-graph optimization.}
Chunk stitching is a chain and cannot by itself correct accumulated drift.
The backend therefore detects revisited places with the SALAD~\citep{izquierdo2024salad} visual place-recognition descriptor, runs a mini-chunk inference to align a detected loop frame back to its home chunk, and adds the resulting $\mathrm{Sim}(3)$ constraint to a pose graph over the chunk transforms.
A $\mathrm{Sim}(3)$ pose-graph optimization then distributes the loop constraints across the chain, pulling the trajectory back onto itself at revisits.
The backend uses neither global bundle adjustment nor persistent submaps: it optimizes only the compact graph of per-chunk similarity edges, keeping the correction lightweight.

\paragraph{Decoupled Gaussian seam smoothing.}
Even after alignment and loop closure, per-chunk stitching leaves a small pose discontinuity at every seam, which inflates the translational relative pose error (RPE$_t$) although the global trajectory remains accurate.
Rather than blending poses across the overlap, we keep the globally consistent, overlap-deduplicated trajectory and apply a temporal Gaussian low-pass that removes only the seam discontinuities.
Crucially, translation and rotation use decoupled bandwidths: a wide translation bandwidth $\sigma_t$, since camera positions vary smoothly, and a narrow rotation bandwidth $\sigma_r$, so that genuine turns are not lagged.
Translation is filtered directly on the camera centres with a one-dimensional Gaussian; rotation uses a windowed $SO(3)$ weighted mean with Gaussian weights.
The filter relies only on the smooth-motion prior and uses no ground truth.

\paragraph{End-to-end constant cost.}
Because every stage operates on a bounded window or on the compact per-chunk pose graph, the backend adds only bounded overhead per frame: the front-end stays $O(1)$, alignment and smoothing are local, and loop closure touches a graph whose size grows with the number of chunks, not frames.
The backend thus scales the training-free, constant-cost paradigm from bounded scenes to street-level trajectories, complementing the higher-capacity but far heavier VGGT-Long~\citep{deng2026vggtlong} and DA3-Streaming~\citep{lin2025depthanything3} systems against which we benchmark in \cref{sec:exp:pose_street}.

\section{BLS-20K: A Bounded Long-Sequence Benchmark}
\label{sec:bls10k}

Existing long-sequence benchmarks for streaming geometry predominantly emphasize either short indoor snippets or unbounded ultra-long sequences such as Long3D~\citep{yuan2026infinitevggt}.
In such open-world, large-scale settings, the camera continuously explores novel spaces, causing tracking errors to accumulate alongside expanding scene coverage.
Consequently, their primary evaluation objective centers on camera pose tracking and backend global optimization over extended sequences.
Through extensive analysis and experimentation on existing online streaming models, we argue that such benchmarks are insufficient in two major aspects.
First, nearly all online streaming models inevitably collapse when continuously inferring over ever-expanding spaces because they cannot maintain an unbounded context under finite computational resources; thus, online streaming models should instead prioritize evaluating resistance to drift and cumulative error during perpetual inference within bounded content.
Second, existing ultra-long sequence benchmarks are typically tailored to isolated metrics and domain scopes (e.g., Long3D~\citep{yuan2026infinitevggt} focusing on indoor long-sequence 3D reconstruction and Waymo~\citep{sun2020waymo} emphasizing outdoor long-sequence pose estimation), leaving a noticeable void for a unified benchmark that spans diverse indoor and outdoor environments while concurrently evaluating multiple 3D metrics.

To bridge this gap, we introduce \textbf{BLS-20K} (Bounded Long Sequence 20K), an ultra-long streaming benchmark captured within bounded scenes with an average sequence length exceeding $20{,}000$ frames, encompassing diverse scene domains ranging from object-centric to indoor and outdoor environments.
In our setup, the camera repeatedly revisits a spatially bounded environment over tens of thousands of frames, where the effective spatial footprint remains finite without continuous exploration into unseen areas, while the temporal inference horizon is virtually unbounded.

\begin{figure}[t]
  \centering
  \includegraphics[width=1.0\linewidth]{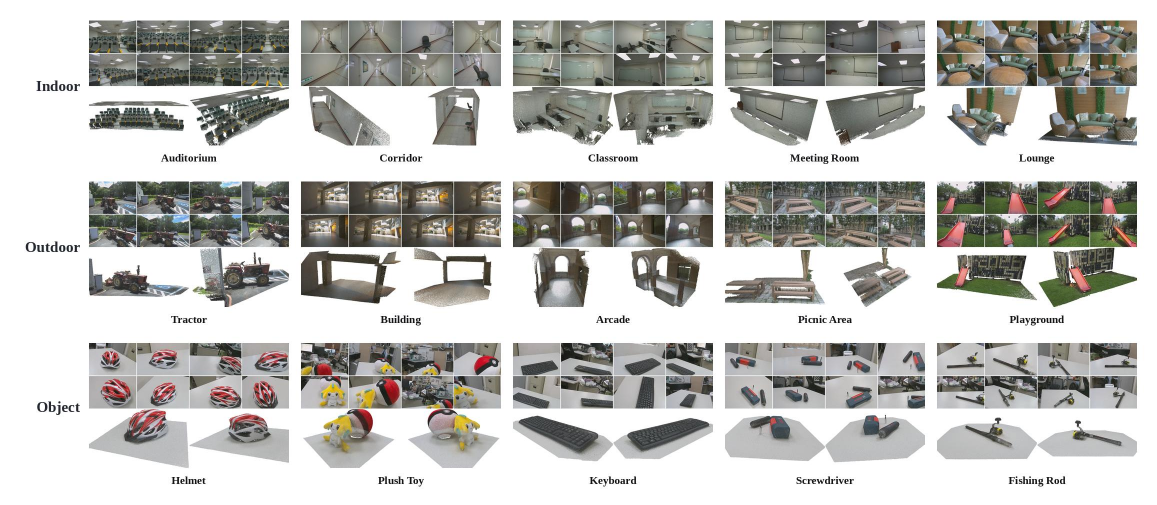}
  \caption{\textbf{The fifteen scenes of BLS-20K.}
  One representative frame per scene, grouped by domain: five indoor, five outdoor, and five object-centric captures.
  Indoor and outdoor scenes are released at the full rectified resolution, object scenes as a centre crop with correspondingly adjusted intrinsics.
  Every scene is a single uninterrupted handheld take exceeding $20{,}000$ frames in which the camera repeatedly revisits the same bounded region.
  }
  \label{fig:bls20k_gallery}
\end{figure}

This regime decouples and isolates long-horizon stability from raw spatial coverage, directly testing whether constant-memory models can preserve coherent, consistent 3D inference capabilities as the same geometric structures are observed repeatedly.

\paragraph{Capture setup.}
BLS-20K contains fifteen sequences distributed evenly over three domains, five indoor, five outdoor, and five object-centric scenes, each acquired as a single uninterrupted handheld take whose length exceeds $20{,}000$ frames.
Recording uses a ZED X stereo camera streaming rectified $1920\times1200$ imagery at $60$\,fps, while photometric control is left automatic under a per-domain maximum-exposure ceiling so that fast handheld motion does not introduce blur.
Each take follows a closed-loop motion pattern, and begins and ends at the same marked position.
Because the operator revisits the same bounded region again and again, the spatial footprint saturates early while the frame count keeps growing, which is precisely the regime the benchmark is designed to probe.
The released data exposes the left camera of the stereo pair as a single pinhole view, at the full rectified resolution for indoor and outdoor scenes and as a centre crop with correspondingly adjusted intrinsics for object scenes.
Every frame carries an RGB image, a metric depth map, a binary validity mask, and a $6$-DoF camera-to-world pose, all expressed in the same pinhole camera space and a common gravity-aligned metric world frame.
\Cref{fig:bls20k_gallery} shows one representative frame from each of the fifteen scenes.

\paragraph{Processing pipeline.}
Trajectories are initialized by visual-inertial odometry over the whole take, which fixes the metric scale.
A temporally stratified set of keyframes is then reconstructed by structure from motion, with the factory rectified intrinsics held fixed and the odometry prior guiding triangulation.
The bundle-adjusted keyframe skeleton is re-anchored to the odometry through a similarity transform, so that the recovered trajectory remains metric.
This keyframe correction is propagated to every intermediate frame, and independently registered held-out frames confirm that the interpolated poses agree with direct registration.
Object scenes follow a variant of this procedure.
There the stereo rig is held rigid throughout bundle adjustment, which keeps the narrow-baseline reconstruction metric.
The keyframe poses are then refined by a rig-constrained photometric optimization over a Gaussian-splatting model of the object, against which the remaining frames are subsequently aligned.
Dense geometry is reconstructed once per scene rather than once per frame.
Keyframe depth comes from a learned stereo matcher~\citep{wen2025foundationstereo}, verified against a calibration target and cross-checked against an alternative stereo network~\citep{min2025s2m2}.
These depths are back-projected into a global point cloud, deduplicated on a fine voxel grid, and manually cleaned.
The cleaned cloud then constrains a truncated signed-distance fusion, whose mesh serves as the single geometric reference for the entire sequence.
Per-frame depth maps and validity masks are obtained by ray-casting that mesh from each frame's pose.
This is a deliberate design choice.
Because every frame reads from one common surface, the released depth is mutually consistent along the whole stream by construction, whereas per-frame stereo estimates would inject their own drift into the very quantity the benchmark is meant to measure.
Finally, every frame of every sequence passes an additional manual inspection.
Frames showing obvious pose error, or a poorly aligned overlay between the rendered depth discontinuities and the observed object boundaries, are discarded, which keeps depth and pose error under control across the entire sequence.

\paragraph{Statistics and comparison to existing datasets.}
The three domains bound space at different scales, from a single object to a room and to an open outdoor area, while the stream length stays uniformly at or above the $10^4$-frame scale across all of them.
\Cref{tab:bls20k_datasets} places BLS-20K among the benchmarks commonly used for streaming geometry.
Indoor benchmarks~\citep{shotton2013scenes, azinovic2022neural, dai2017scannet} and driving datasets~\citep{geiger2012kitti, sun2020waymo} alike sit one to two orders of magnitude below it in sequence length, and each covers a single domain.
Unlike unbounded ultra-long datasets~\citep{yuan2026infinitevggt} whose spatial extent scales with sequence length, BLS-20K holds the spatial extent fixed while pushing the temporal horizon beyond $20{,}000$ frames, and unlike short indoor benchmarks~\citep{shotton2013scenes, azinovic2022neural} it stresses repeated revisits rather than one-shot coverage.
To our knowledge it is the only benchmark that combines object-centric, indoor, and outdoor domains at this sequence length, and it supplies per-frame RGB, metric depth, a validity mask, and pose in every one of them.
\begin{wtable}[t]
\centering
\caption{\textbf{BLS-20K against benchmarks commonly used for streaming geometry.}
\emph{Domain} marks whether a dataset covers object-centric, indoor, and outdoor scenes.
\emph{Extent} separates datasets whose observed space stays bounded as the sequence grows from those in which the camera keeps exploring new space, and \emph{Revisit} marks datasets in which the same geometry is observed repeatedly over the stream.
BLS-20K is the only entry that spans all three domains at the $10^4$-frame scale while keeping the observed space bounded, and the only one that ships a validity mask alongside RGB, metric depth, and pose for every frame.
}
\label{tab:bls20k_datasets}
\renewcommand{\arraystretch}{1.0}
\setlength{\tabcolsep}{5pt}
\footnotesize
\resizebox{\linewidth}{!}{%
\begin{tabular}{l ccc cc cc l}
\toprule
\multirow{2}{*}[-3pt]{Dataset} & \multicolumn{3}{c}{Domain} & \multirow{2}{*}[-3pt]{\#Scenes} & \multirow{2}{*}[-3pt]{\makecell{Frames\\per seq.}} & \multirow{2}{*}[-3pt]{Extent} & \multirow{2}{*}[-3pt]{Revisit} & \multirow{2}{*}[-3pt]{Per-frame annotation} \\
\cmidrule(lr){2-4}
 & Obj. & In. & Out. & & & & & \\
\midrule
7-Scenes~\citep{shotton2013scenes}      & --           & \checkmark & --         & 7      & 0.5--1K   & Bounded   & \checkmark & RGB, depth, pose \\
NRGBD~\citep{azinovic2022neural}        & --           & \checkmark & --         & 10     & 1--2K     & Bounded   & \checkmark & RGB, depth, pose \\
ScanNet~\citep{dai2017scannet}          & --           & \checkmark & --         & 1{,}513 & 0.5--5K  & Bounded   & \checkmark & RGB, depth, pose \\
ETH3D~\citep{schops2017multi}           & --           & \checkmark & \checkmark & 13     & 14--76    & Bounded   & --         & RGB, depth, pose \\
KITTI Odometry~\citep{geiger2012kitti}  & --           & --         & \checkmark & 11     & 0.3--4.5K & Unbounded & --         & RGB, pose \\
Waymo~\citep{sun2020waymo}              & --           & --         & \checkmark & 1{,}150 & ${\sim}0.2$K & Unbounded & --         & RGB, pose \\
Long3D~\citep{yuan2026infinitevggt}     & --           & \checkmark & --         & 5      & 2.1--9.5K & Unbounded & --         & RGB, global point cloud \\
\midrule
\textbf{BLS-20K (Ours)}                 & \checkmark   & \checkmark & \checkmark & 15     & \best{$>20$K} & Bounded   & \checkmark & RGB, depth, mask, pose \\
\bottomrule
\end{tabular}%
}
\end{wtable}

\paragraph{Evaluation protocol for very long point clouds.}
Sequences at the $10^4$-frame scale produce dense point clouds at which standard registration pipelines become computationally prohibitive and unstable.
BLS-20K therefore adopts a robust multi-stage evaluation pipeline. The raw dense point cloud is first downsampled to a tractable resolution. To resolve the inherent scale ambiguity of predictions, a global isotropic scale factor is determined via the Root-Mean-Square spatial spread ratio relative to the ground truth centroid. Utilizing an initial camera pose prior, the alignment is then refined through a coarse-to-fine two-stage ICP, upon which all metrics are computed.

\section{Experiments}
\label{sec:exp}

We evaluate \model{} against existing streaming models across indoor, outdoor, bounded ultra-long, and driving scenarios, covering 3D reconstruction (\cref{sec:exp:recon}), video depth estimation (\cref{sec:exp:depth}), camera pose estimation (\cref{sec:exp:pose}), and inference efficiency (\cref{sec:exp:efficiency}), followed by ablation studies (\cref{sec:ablation}).
The proposed BLS-20K benchmark carries reference geometry, metric depth, and poses for every frame, so it contributes a bounded ultra-long comparison to each of the first three tasks.

\paragraph{Implementation details.}
The \model{} front-end uses a single unified configuration across all benchmarks, which our ablation campaign (\cref{sec:ablation}) selects as the best overall operating point: an anchor-zone budget of $B_{\mathrm{FCRA}}{=}450$K tokens and an SSTC candidate-zone budget of $B_{\mathrm{SSTC}}{=}150$K tokens (a 3:1 ratio, $600$K in total), from which the number of anchor frames per layer is derived automatically for the input resolution (\cref{eq:fcra_budget}); at $518{\times}392$ this yields $A{=}18$ anchors per layer, of which $K{=}14$ are pinned by the temporal anchor pin so that $D{=}4$ slots remain dynamic.
Displaced anchors are dropped, and the recent-anchor deferral keeps a one-frame tail complete.
Within SSTC the smoothing coefficient is $\alpha{=}0.3$ and the hybrid scoring balance is $\beta{=}0.3$.
Inputs are processed at $518{\times}392$ resolution, yielding $M{=}1{,}041$ tokens per frame through $L{=}24$ decoder layers.
LHOB splits each stream into chunks of $50$ frames with a $25$-frame overlap, runs each chunk as one constant-cost \model{} forward pass with a reset cache, aligns overlapping chunks with a robust similarity fit whose scale and rigid components are composed separately, enables loop closure, and applies decoupled Gaussian seam smoothing with translation bandwidth $\sigma_t{=}10$ and rotation bandwidth $\sigma_r{=}4$.

\paragraph{Baselines and adaptations.}
The methods most closely related to the front-end of \model{} are OVGGT, Evict3R and InfiniteVGGT~\citep{lu2026ovggt, mahdi2025evict3r,yuan2026infinitevggt}, all built on the causal architecture of StreamVGGT~\citep{zhuo2026streamvggt}, which serves as the full-cache reference.
InfiniteVGGT uses its default fixed budget; for Evict3R, which specifies a retention ratio rather than an absolute budget, we report both the original and a budget-matched variant (Evict3R$^\dagger$) calibrated to a $600$K constant budget. We further evaluate two recent cache-management schemes: FrameVGGT~\citep{xu2026framevggt}, which organizes its bounded memory into frame-wise units, and GHOST~\citep{chen2026ghost}, a hierarchical eviction scheme, both aligned to this same budget constraint.
We also compare against Spann3R~\citep{wang2024spann3r}, CUT3R~\citep{wang2025cut3r}, TTT3R~\citep{chen2025ttt3r}, and Point3R~\citep{wu2025point3r}.
To ensure a fair evaluation across all sequence lengths, we adapt baselines whose official implementations cannot natively handle long inputs or whose memory readings would reflect data staging rather than model inference; all adaptations preserve the original weights and inference logic and change only data loading and batching.
Spann3R uses its original pairwise forward pass with all frames held in CPU memory and moved to the GPU only on demand.
CUT3R, whose official pipeline loads every frame onto the GPU for batch encoding before sequential decoding, is restructured to encode and decode each frame sequentially, which keeps it stable at every tested length.
Point3R shares the same batch-encoding bottleneck and is run with a chunked strategy that encodes frames in groups of ten before per-chunk decoding.
For street-level long-horizon evaluation we compare against the chunk-stitching systems VGGT-Long~\citep{deng2026vggtlong} and DA3-Streaming~\citep{lin2025depthanything3}, both run with their released configurations under a sequential chunked-streaming protocol matched to ours, with input data resident in CPU memory and moved to the GPU on demand.

\begin{wtable}[!tp]
\centering
\caption{Quantitative comparison on 7-Scenes~\citep{shotton2013scenes} and NRGBD~\citep{azinovic2022neural} across sequence lengths.
Evict3R$^\dagger$ denotes Evict3R with its pruning rate calibrated to a 600K-token budget; budget configurations of the remaining methods are given in \cref{sec:exp}.
\best{Best} and \second{second-best} among reported methods are highlighted.}
\label{tab:indoor}
\renewcommand{\arraystretch}{1.0}
\setlength{\tabcolsep}{3pt}
\footnotesize
\resizebox{\linewidth}{!}{%
\begin{tabular}{l c cc cc cc c cc cc cc}
\toprule
\multirow{3}{*}[-6pt]{Method} & \multicolumn{7}{c}{7-Scenes} & \multicolumn{7}{c}{NRGBD} \\
\cmidrule(lr){2-8} \cmidrule(lr){9-15}
 & \multirow{2}{*}[-3pt]{\makecell{Seq.\\Len.}}
 & \multicolumn{2}{c}{Acc $\downarrow$} & \multicolumn{2}{c}{Comp $\downarrow$} & \multicolumn{2}{c}{NC $\uparrow$}
 & \multirow{2}{*}[-3pt]{\makecell{Seq.\\Len.}}
 & \multicolumn{2}{c}{Acc $\downarrow$} & \multicolumn{2}{c}{Comp $\downarrow$} & \multicolumn{2}{c}{NC $\uparrow$} \\
\cmidrule(lr){3-4} \cmidrule(lr){5-6} \cmidrule(lr){7-8}
\cmidrule(lr){10-11} \cmidrule(lr){12-13} \cmidrule(lr){14-15}
 &  & Mean & Med. & Mean & Med. & Mean & Med.
 &  & Mean & Med. & Mean & Med. & Mean & Med. \\
\midrule
Spann3R~\citep{wang2024spann3r}             & \multirow{12}{*}{200} & 0.215 & 0.131 & 0.122 & 0.063 & 0.535 & 0.550
                 & \multirow{12}{*}{100} & 0.111 & 0.069 & 0.045 & 0.015 & 0.636 & 0.733 \\
CUT3R~\citep{wang2025cut3r}                 &  & 0.087 & 0.048 & 0.045 & 0.014 & 0.566 & 0.601
                 &  & 0.039 & 0.024 & \second{0.013} & \second{0.004} & 0.645 & 0.748 \\
Point3R~\citep{wu2025point3r}             &  & 0.041 & 0.019 & \second{0.023} & \second{0.006} & 0.579 & 0.622
                 &  & 0.046 & 0.028 & 0.016 & \second{0.004} & 0.662 & 0.775 \\
TTT3R~\citep{chen2025ttt3r}                 &  & 0.027 & 0.015 & \second{0.023} & \best{0.005} & 0.582 & 0.627
                 &  & 0.031 & 0.019 & \best{0.012} & \second{0.004} & 0.650 & 0.756 \\
StreamVGGT~\citep{zhuo2026streamvggt}      &  & 0.038 & 0.014 & 0.029 & 0.007 & 0.583 & 0.628
                 &  & 0.024 & 0.014 & \second{0.013} & \best{0.003} & 0.663 & 0.777 \\
Evict3R~\citep{mahdi2025evict3r}            &  & \multicolumn{6}{c}{OOM}
                 &  & 0.025 & 0.015 & \second{0.013} & \best{0.003} & 0.664 & 0.781 \\
Evict3R$^\dagger$~\citep{mahdi2025evict3r}  &  & 0.041 & 0.014 & 0.029 & 0.008 & 0.584 & 0.630
                 &  & 0.037 & 0.024 & 0.014 & \second{0.004} & 0.658 & 0.772 \\
InfiniteVGGT~\citep{yuan2026infinitevggt}   &  & 0.046 & 0.016 & 0.031 & 0.008 & 0.582 & 0.627
                 &  & 0.035 & 0.022 & 0.014 & \best{0.003} & 0.669 & 0.787 \\
OVGGT~\citep{lu2026ovggt}                   &  & 0.028 & \second{0.009} & 0.041 & 0.007 & 0.586 & 0.634
                 &  & 0.027 & 0.018 & \best{0.012} & \best{0.003} & 0.666 & 0.787 \\
FrameVGGT~\citep{xu2026framevggt}           &  & 0.032 & 0.011 & 0.024 & \best{0.005} & \second{0.588} & \second{0.636}
                 &  & \second{0.021} & \second{0.013} & \best{0.012} & \best{0.003} & 0.688 & \second{0.825} \\
GHOST~\citep{chen2026ghost}                 &  & \second{0.022} & \best{0.007} & 0.026 & \best{0.005} & 0.587 & 0.634
                 &  & 0.051 & 0.023 & 0.032 & 0.006 & \best{0.759} & \best{0.931} \\
\textbf{Ours}                               &  & \best{0.019} & \best{0.007} & \best{0.020} & \best{0.005} & \best{0.590} & \best{0.640}
                 &  & \best{0.018} & \best{0.011} & \best{0.012} & \best{0.003} & \second{0.689} & 0.819 \\
\midrule
Spann3R~\citep{wang2024spann3r}             & \multirow{12}{*}{500} & 0.343 & 0.263 & 0.154 & 0.085 & 0.515 & 0.521
                 & \multirow{12}{*}{300} & 0.346 & 0.221 & 0.175 & 0.099 & 0.558 & 0.586 \\
CUT3R~\citep{wang2025cut3r}                 &  & 0.194 & 0.143 & 0.092 & 0.034 & 0.527 & 0.538
                 &  & 0.244 & 0.136 & 0.081 & 0.019 & 0.575 & 0.613 \\
Point3R~\citep{wu2025point3r}             &  & 0.056 & 0.025 & 0.031 & 0.012 & 0.555 & 0.584
                 &  & 0.076 & 0.042 & \second{0.014} & \second{0.004} & 0.624 & 0.707 \\
TTT3R~\citep{chen2025ttt3r}                 &  & 0.065 & 0.037 & 0.030 & 0.006 & 0.552 & 0.578
                 &  & 0.102 & 0.043 & 0.026 & 0.005 & 0.610 & 0.678 \\
StreamVGGT~\citep{zhuo2026streamvggt}      &  & \multicolumn{6}{c}{OOM}
                 &  & \multicolumn{6}{c}{OOM} \\
Evict3R~\citep{mahdi2025evict3r}            &  & \multicolumn{6}{c}{OOM}
                 &  & \multicolumn{6}{c}{OOM} \\
Evict3R$^\dagger$~\citep{mahdi2025evict3r}  &  & 0.029 & \second{0.008} & 0.023 & \second{0.004} & \second{0.561} & 0.592
                 &  & 0.037 & 0.023 & \second{0.014} & \best{0.003} & 0.648 & 0.753 \\
InfiniteVGGT~\citep{yuan2026infinitevggt}   &  & 0.040 & 0.015 & 0.024 & 0.005 & \second{0.561} & 0.593
                 &  & 0.053 & 0.031 & 0.024 & 0.005 & 0.646 & 0.751 \\
OVGGT~\citep{lu2026ovggt}                   &  & \second{0.024} & \second{0.008} & \second{0.020} & \second{0.004} & \second{0.561} & 0.592
                 &  & 0.039 & \second{0.022} & 0.018 & \second{0.004} & 0.643 & 0.742 \\
FrameVGGT~\citep{xu2026framevggt}           &  & 0.034 & 0.012 & \second{0.020} & \second{0.004} & \best{0.562} & \best{0.595}
                 &  & \second{0.035} & \second{0.022} & 0.016 & \second{0.004} & 0.658 & \second{0.771} \\
GHOST~\citep{chen2026ghost}                 &  & 0.070 & 0.028 & 0.046 & 0.005 & 0.558 & 0.587
                 &  & 0.047 & 0.023 & 0.029 & \second{0.004} & \best{0.697} & \best{0.839} \\
\textbf{Ours}                               &  & \best{0.019} & \best{0.006} & \best{0.018} & \best{0.003} & \best{0.562} & \second{0.594}
                 &  & \best{0.027} & \best{0.017} & \best{0.013} & \second{0.004} & \second{0.659} & \second{0.771} \\
\midrule
Spann3R~\citep{wang2024spann3r}             & \multirow{12}{*}{1000} & 0.340 & 0.262 & 0.154 & 0.092 & 0.508 & 0.510
                 & \multirow{12}{*}{500} & 0.516 & 0.342 & 0.225 & 0.130 & 0.552 & 0.578 \\
CUT3R~\citep{wang2025cut3r}                 &  & 0.240 & 0.166 & 0.102 & 0.015 & 0.513 & 0.516
                 &  & 0.328 & 0.247 & 0.157 & 0.085 & 0.562 & 0.592 \\
Point3R~\citep{wu2025point3r}             &  & 0.068 & 0.028 & 0.025 & 0.006 & 0.533 & 0.549
                 &  & 0.116 & 0.049 & 0.027 & \best{0.004} & 0.620 & 0.698 \\
TTT3R~\citep{chen2025ttt3r}                 &  & 0.126 & 0.080 & 0.050 & 0.010 & 0.525 & 0.535
                 &  & 0.169 & 0.082 & 0.096 & 0.015 & 0.594 & 0.647 \\
StreamVGGT~\citep{zhuo2026streamvggt}      &  & \multicolumn{6}{c}{OOM}
                 &  & \multicolumn{6}{c}{OOM} \\
Evict3R~\citep{mahdi2025evict3r}            &  & \multicolumn{6}{c}{OOM}
                 &  & \multicolumn{6}{c}{OOM} \\
Evict3R$^\dagger$~\citep{mahdi2025evict3r}  &  & 0.047 & 0.028 & 0.028 & 0.005 & \second{0.537} & \second{0.554}
                 &  & \second{0.046} & \second{0.027} & \second{0.021} & \best{0.004} & 0.650 & 0.757 \\
InfiniteVGGT~\citep{yuan2026infinitevggt}   &  & 0.061 & 0.031 & 0.035 & 0.014 & \second{0.537} & \second{0.554}
                 &  & 0.070 & 0.046 & 0.037 & 0.008 & 0.642 & 0.743 \\
OVGGT~\citep{lu2026ovggt}                   &  & \best{0.022} & \best{0.006} & \second{0.019} & \second{0.003} & \second{0.537} & \second{0.554}
                 &  & 0.053 & 0.031 & 0.029 & \second{0.006} & 0.642 & 0.739 \\
FrameVGGT~\citep{xu2026framevggt}           &  & \second{0.031} & \second{0.010} & \second{0.019} & \second{0.003} & \best{0.539} & \best{0.556}
                 &  & 0.054 & 0.036 & 0.027 & \second{0.006} & 0.648 & 0.755 \\
GHOST~\citep{chen2026ghost}                 &  & 0.090 & 0.048 & 0.061 & 0.006 & 0.534 & 0.548
                 &  & 0.057 & \second{0.027} & 0.034 & \best{0.004} & \best{0.669} & \best{0.790} \\
\textbf{Ours}                               &  & \best{0.022} & \best{0.006} & \best{0.015} & \best{0.002} & \second{0.537} & \second{0.554}
                 &  & \best{0.037} & \best{0.024} & \best{0.020} & \best{0.004} & \second{0.660} & \second{0.774} \\
\bottomrule
\end{tabular}%
}
\end{wtable}

\subsection{3D Reconstruction}
\label{sec:exp:recon}

\subsubsection{Indoor Sequences}
\label{sec:exp:indoor}
\begin{figure}[t]
  \centering
  \includegraphics[width=0.98\linewidth]{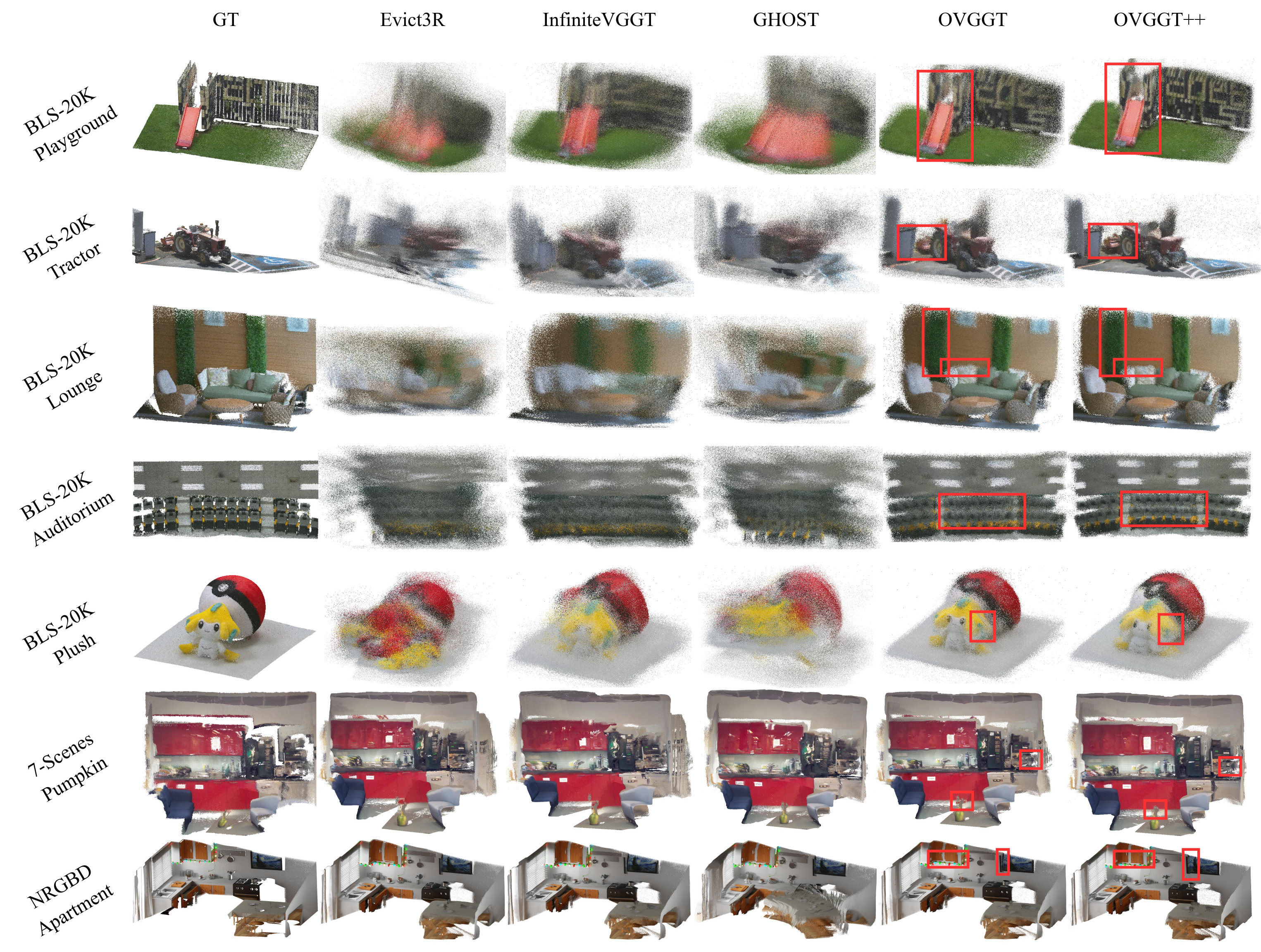}
  \caption{\textbf{Qualitative comparison on 3D reconstruction.}}
  \label{fig:qualitative}
\end{figure}

We evaluate indoor 3D reconstruction on 7-Scenes~\citep{shotton2013scenes} and NRGBD~\citep{azinovic2022neural}, reporting Accuracy (Acc), Completeness (Comp), and Normal Consistency (NC).
Following~\citet{chen2025ttt3r,yuan2026infinitevggt} we sample sequences of $100$ to $500$ frames at stride $2$; as a more challenging stress test we further reduce the stride to $1$ on 7-Scenes, yielding full-sequence input that places greater demands on long-horizon stability.
\Cref{tab:indoor} reports the comparison.
StreamVGGT rapidly exhausts VRAM and cannot continue beyond short sequences, while \model{} holds a constant budget at every length.
On 7-Scenes, \model{} attains the best mean accuracy at all three lengths, and its accuracy remains highly stable from $500$ to $1{,}000$ frames, which indicates that the pinned anchor core keeps long-horizon predictions registered while the dynamic slots follow the camera's exploration.
The margin over the purely token-level Evict3R$^\dagger$ and InfiniteVGGT grows with sequence length, reaching a factor of over two at $1{,}000$ frames.
Furthermore, \model{} consistently matches or improves upon OVGGT across all metrics, most visibly in Completeness on the stride-1 stress test.
On NRGBD, \model{} likewise attains the best mean accuracy at every length among the reported methods.
While frame-organized methods like FrameVGGT perform competitively here since the smooth synthetic trajectories favor caches that keep coherent frame content, the ablations in \cref{sec:ablation} trace this dataset dichotomy to its mechanisms.
Qualitatively, at $500$ frames competing methods exhibit geometric distortion and blurred detail, whereas \model{} preserves sharp structures and coherent geometry (\cref{fig:qualitative}).

\subsubsection{Outdoor Sequences}
\label{sec:exp:outdoor}
For outdoor evaluation we report results on the full sequences of ETH3D~\citep{schops2017multi} without subsampling.
As shown in \cref{tab:eth3d}, \model{} under the unified $600$K configuration delivers stable and superior reconstruction quality in open outdoor scenes. By effectively filtering noisy and redundant tokens, it achieves the lowest mean and median errors in both Accuracy and Completeness among all evaluated methods.

\subsubsection{BLS-20K Sequences}
\label{sec:exp:bls10k}
We further evaluate on the proposed BLS-20K benchmark (\cref{sec:bls10k}), whose bounded scenes, each exceeding $20{,}000$ frames, stress long-horizon stability rather than coverage.
Because the camera keeps revisiting a fixed region, quality measured at growing prefix lengths separates accumulated drift from the difficulty of newly explored space, and we therefore report every task at prefixes of $2{,}000$ and $20{,}000$ frames.
BLS-20K carries a metric depth map and a pose for every frame alongside its reference geometry, so one set of sequences serves all three evaluation tasks: reconstruction here, video depth in \cref{sec:exp:depth}, and camera pose in \cref{sec:exp:pose_indoor}.
\Cref{tab:bls10k} compares \model{} against TTT3R~\citep{chen2025ttt3r} and OVGGT~\citep{lu2026ovggt}. \model{} maintains the most stable reconstruction as the revisit horizon grows, with the margin over the baseline methods widening between the $2{,}000$- and $20{,}000$-frame prefixes.

\begin{table}[htb]
\centering
\caption{Quantitative comparison on full sequences of ETH3D~\citep{schops2017multi}.
Budget configurations of the evaluated methods are given in \cref{sec:exp}.
\best{Best} and \second{second-best} among reported methods are highlighted.}
\label{tab:eth3d}
\renewcommand{\arraystretch}{0.95}
\setlength{\tabcolsep}{5pt}
\footnotesize
{%
\begin{tabular}{l cc cc cc}
\toprule
\multirow{2}{*}[-3pt]{Method} & \multicolumn{2}{c}{Acc $\downarrow$} & \multicolumn{2}{c}{Comp $\downarrow$} & \multicolumn{2}{c}{NC $\uparrow$} \\
\cmidrule(lr){2-3} \cmidrule(lr){4-5} \cmidrule(lr){6-7}
 & Mean & Med. & Mean & Med. & Mean & Med. \\
\midrule
CUT3R~\citep{wang2025cut3r}                & 0.940 & 0.607 & 0.709 & 0.374 & 0.718 & 0.812 \\
TTT3R~\citep{chen2025ttt3r}                & 0.598 & 0.374 & 0.585 & 0.223 & 0.728 & 0.826 \\
StreamVGGT~\citep{zhuo2026streamvggt}     & 0.601 & \second{0.369} & 0.442 & 0.169 & 0.791 & 0.933 \\
Evict3R~\citep{mahdi2025evict3r} & 0.605 & 0.375 & 0.442 & 0.163 & \second{0.792} & \second{0.934} \\
InfiniteVGGT~\citep{yuan2026infinitevggt}  & 0.603 & 0.371 & 0.444 & 0.169 & \second{0.792} & 0.933 \\
OVGGT~\citep{lu2026ovggt}                  & \second{0.565} & 0.370 & \second{0.418} & \second{0.141} & \second{0.792} & 0.933 \\
FrameVGGT~\citep{xu2026framevggt}          & 0.938 & 0.516 & 0.677 & 0.283 & \best{0.793} & \best{0.936} \\
\midrule
\textbf{Ours} &  \best{0.531} & \best{0.312} & \best{0.392} & \best{0.121} & \best{0.793} & 0.932 \\
\bottomrule
\end{tabular}%
}
\end{table}

\begin{wtable}[htb]
\centering
\caption{\textbf{3D reconstruction on the proposed BLS-20K benchmark} (\cref{sec:bls10k}), evaluated across Object, Indoor, and Outdoor domains alongside the Overall average. Results are reported at prefixes of 2{,}000 and 20{,}000 frames. Because every sequence revisits a spatially bounded region, quality measured against prefix length isolates drift accumulation from newly explored space. For brevity, only the mean values of Acc, Comp, and NC are reported. \best{Best} and \second{second-best} among reported methods are highlighted.}
\label{tab:bls10k}
\renewcommand{\arraystretch}{1.0}
\setlength{\tabcolsep}{3.5pt}
\footnotesize
\resizebox{\linewidth}{!}{%
\begin{tabular}{l c  ccc ccc ccc ccc}
\toprule
\multirow{2}{*}[-3pt]{Method} & \multirow{2}{*}[-3pt]{\makecell{Seq.\\Len.}}
& \multicolumn{3}{c}{Object} & \multicolumn{3}{c}{Indoor} & \multicolumn{3}{c}{Outdoor} & \multicolumn{3}{c}{Overall} \\
\cmidrule(lr){3-5} \cmidrule(lr){6-8} \cmidrule(lr){9-11} \cmidrule(lr){12-14}
& & Acc $\downarrow$ & Comp $\downarrow$ & NC $\uparrow$ & Acc $\downarrow$ & Comp $\downarrow$ & NC $\uparrow$ & Acc $\downarrow$ & Comp $\downarrow$ & NC $\uparrow$ & Acc $\downarrow$ & Comp $\downarrow$ & NC $\uparrow$ \\
\midrule
StreamVGGT~\citep{zhuo2026streamvggt}  & \multirow{4}{*}{2{,}000} & \multicolumn{12}{c}{OOM} \\
TTT3R~\citep{chen2025ttt3r}             & & 0.036 & \second{0.002} & 0.545 & 0.378 & 0.027 & 0.537 & 0.232 & \second{0.031} & \second{0.584} & 0.215 & \second{0.020} & 0.555 \\
OVGGT~\citep{lu2026ovggt}               & & \second{0.017} & \best{0.001} & \best{0.560} & \second{0.096} & \second{0.017} & \second{0.611} & \second{0.101} & \best{0.019} & 0.575 & \second{0.072} & \best{0.012} & \second{0.582} \\
\textbf{Ours}                           & & \best{0.010} & \best{0.001} & \second{0.555} & \best{0.070} & \best{0.016} & \best{0.631} & \best{0.070} & \best{0.019} & \best{0.616} & \best{0.050} & \best{0.012} & \best{0.600} \\
\midrule
StreamVGGT~\citep{zhuo2026streamvggt}  & \multirow{4}{*}{20{,}000} & \multicolumn{12}{c}{OOM} \\
TTT3R~\citep{chen2025ttt3r}             & & 0.037 & \second{0.005} & \best{0.546} & 0.378 & 0.027 & 0.537 & 0.329 & 0.025 & 0.537 & 0.248 & 0.019 & 0.540 \\
OVGGT~\citep{lu2026ovggt}               & & \second{0.017} & \best{0.001} & \second{0.542} & \second{0.118} & \second{0.018} & \second{0.571} & \second{0.123} & \second{0.020} & \second{0.548} & \second{0.086} & \second{0.013} & \second{0.553} \\
\textbf{Ours}                           & & \best{0.011} & \best{0.001} & 0.539 & \best{0.076} & \best{0.014} & \best{0.606} & \best{0.075} & \best{0.019} & \best{0.606} & \best{0.054} & \best{0.011} & \best{0.584} \\
\bottomrule
\end{tabular}%
}
\end{wtable}

\subsection{Video Depth Estimation}
\label{sec:exp:depth}
Beyond 3D reconstruction we evaluate long-sequence video depth, which better reflects per-frame local geometric accuracy than direct point evaluation.
\Cref{tab:video_depth} reports depth metrics on Bonn~\citep{palazzolo2019refusion} and KITTI~\citep{geiger2013vision}, both of which contain dynamic objects.
OVGGT leads every KITTI column by a wide margin, since redundant cached tokens inject substantial noise on outdoor driving scenes that selective retention filters out.
Building on this, \model{} demonstrates superior performance on the indoor Bonn sequences, surpassing all baselines and remaining stable as the sequence length increases.

\begin{wtable}[t]
\centering
\caption{Video depth evaluation on Bonn~\citep{palazzolo2019refusion} and KITTI~\citep{geiger2013vision} across sequence lengths.
\best{Best} and \second{second-best} among reported methods are highlighted.
}
\label{tab:video_depth}
\renewcommand{\arraystretch}{0.95}
\setlength{\tabcolsep}{5pt}
\footnotesize
\resizebox{\linewidth}{!}{%
\begin{tabular}{l ccc ccc ccc ccc}
\toprule
& \multicolumn{6}{c}{Bonn} & \multicolumn{6}{c}{KITTI} \\
\cmidrule(lr){2-7} \cmidrule(lr){8-13}
\multirow{2}{*}[-3pt]{Method}
& \multicolumn{3}{c}{Abs Rel $\downarrow$} & \multicolumn{3}{c}{$\delta\!<\!1.25$ $\uparrow$}
& \multicolumn{3}{c}{Abs Rel $\downarrow$} & \multicolumn{3}{c}{$\delta\!<\!1.25$ $\uparrow$} \\
\cmidrule(lr){2-4} \cmidrule(lr){5-7} \cmidrule(lr){8-10} \cmidrule(lr){11-13}
& 100 & 300 & 500 & 100 & 300 & 500 & 100 & 300 & 500 & 100 & 300 & 500 \\
\midrule
StreamVGGT~\citep{zhuo2026streamvggt}
  & \second{0.055} & -- & -- & \second{0.974} & -- & --
  & 0.166 & -- & -- & 0.740 & -- & -- \\
Evict3R$^\dagger$~\citep{mahdi2025evict3r}
  & 0.072 & 0.074 & 0.067 & 0.959 & 0.943 & 0.956
  & 0.200 & 0.271 & 0.206 & 0.636 & 0.543 & \second{0.733} \\
InfiniteVGGT~\citep{yuan2026infinitevggt}
  & 0.056 & 0.073 & 0.070 & \best{0.975} & \second{0.957} & \second{0.960}
  & 0.165 & 0.249 & 0.257 & 0.742 & 0.556 & 0.577 \\
OVGGT~\citep{lu2026ovggt}
  & 0.059 & \second{0.071} & \second{0.066} & \best{0.975} & 0.956 & 0.959
  & \second{0.157} & \best{0.165} & \best{0.161} & \second{0.774} & \best{0.775} & \best{0.780} \\
\textbf{Ours}
  & \best{0.049} & \best{0.064} & \best{0.061} & 0.973 & \best{0.961} & \best{0.963}
  & \best{0.153} & \second{0.172} & \second{0.190} & \best{0.779} & \second{0.753} & 0.731 \\
\bottomrule
\end{tabular}
}
\end{wtable}

\paragraph{Bounded long sequences.}
Since the sequences in Bonn and KITTI fall short of the ultra-long horizons targeted in this work, we repeat the protocol on BLS-20K, split by domain and extended to $20{,}000$-frame prefixes (\cref{tab:bls20k_depth}).
The reference depth of every frame is raycast from a single manually verified mesh (\cref{sec:bls10k}) to ensure global consistency. Consequently, any error that grows over time explicitly reflects model drift rather than ground truth inconsistency, avoiding the ambiguity of per-frame stereo methods.
Consistent with this, the performance gap between \model{} and the baseline methods widens significantly as the prefix length grows. This advantage is most pronounced on the outdoor split at the $20{,}000$-frame horizon, whose revisits are the most widely separated in time and therefore rely heavily on the stable long-range anchors preserved by \model{}.
\begin{wtable}[t]
\centering
\caption{\textbf{Video depth evaluation on the proposed BLS-20K benchmark} (\cref{sec:bls10k}), split by domain and reported at prefixes of 2{,}000 and 20{,}000 frames.
\best{Best} and \second{second-best} among reported methods are highlighted.
}
\label{tab:bls20k_depth}
\renewcommand{\arraystretch}{1.0}
\setlength{\tabcolsep}{5pt}
\footnotesize
\resizebox{\linewidth}{!}{%
\begin{tabular}{l c cc cc cc cc}
\toprule
\multirow{2}{*}[-3pt]{Method} & \multirow{2}{*}[-3pt]{\makecell{Seq.\\Len.}}
& \multicolumn{2}{c}{Object} & \multicolumn{2}{c}{Indoor} & \multicolumn{2}{c}{Outdoor} & \multicolumn{2}{c}{Overall} \\
\cmidrule(lr){3-4} \cmidrule(lr){5-6} \cmidrule(lr){7-8} \cmidrule(lr){9-10}
& & Abs Rel $\downarrow$ & $\delta \!<\! 1.25$ $\uparrow$ & Abs Rel $\downarrow$ & $\delta \!<\! 1.25$ $\uparrow$ & Abs Rel $\downarrow$ & $\delta \!<\! 1.25$ $\uparrow$ & Abs Rel $\downarrow$ & $\delta \!<\! 1.25$ $\uparrow$ \\
\midrule
StreamVGGT~\citep{zhuo2026streamvggt}  & \multirow{4}{*}{2{,}000} & \multicolumn{8}{c}{OOM} \\
TTT3R~\citep{chen2025ttt3r}             & & 0.047 & 0.990 & 0.089 & 0.919 & 0.123 & 0.898 & 0.086 & \second{0.936} \\
OVGGT~\citep{lu2026ovggt}               & & \second{0.023} & \best{0.993} & \second{0.033} & \best{0.989} & \second{0.049} & \second{0.982} & \second{0.035} & \best{0.988} \\
\textbf{Ours}                           & & \best{0.022} & \best{0.993} & \best{0.031} & \second{0.988} & \best{0.043} & \best{0.984} & \best{0.032} & \best{0.988} \\
\midrule
StreamVGGT~\citep{zhuo2026streamvggt}  & \multirow{4}{*}{20{,}000} & \multicolumn{8}{c}{OOM} \\
TTT3R~\citep{chen2025ttt3r}             & & 0.049 & 0.989 & 0.092 & 0.912 & 0.128 & 0.883 & 0.090 & 0.928 \\
OVGGT~\citep{lu2026ovggt}               & & \best{0.023} & \best{0.995} & \second{0.044} & \best{0.982} & \second{0.061} & \second{0.970} & \second{0.043} & \second{0.982} \\
\textbf{Ours}                           & & \second{0.026} & \second{0.990} & \best{0.041} & \second{0.978} & \best{0.046} & \best{0.983} & \best{0.038} & \best{0.984} \\
\bottomrule
\end{tabular}%
}
\end{wtable}

\subsection{Camera Pose Estimation}
\label{sec:exp:pose}

\subsubsection{Bounded Scenes}
\label{sec:exp:pose_indoor}
We evaluate camera pose on TUM-Dynamic~\citep{sturm2012benchmark} and ScanNet~\citep{dai2017scannet}, both containing dynamic objects and complex camera motion (\cref{tab:pose_indoor}), and on the proposed BLS-20K (\cref{tab:bls20k_pose}). All three are bounded-scene benchmarks, which separates them from the street-level trajectories of \cref{sec:exp:pose_street}. While TUM-Dynamic and ScanNet are evaluated up to $1{,}000$ frames, BLS-20K extends the evaluation horizon to $20{,}000$ frames to stress ultra-long trajectory stability. OVGGT already demonstrates strong Absolute Trajectory Error (ATE). Building upon this, \cref{tab:pose_indoor} shows that \model{} extends this advantage by establishing the lowest ATE across both TUM-Dynamic and ScanNet at extended horizons. Furthermore, \cref{tab:bls20k_pose} demonstrates that this robustness holds even at the $20{,}000$-frame extreme: \model{} maintains the lowest ATE across all BLS-20K domains, effectively suppressing the severe cumulative drift that plagues purely token-level methods over ultra-long sequences.

\begin{wtable}[t]
\centering
\caption{Camera pose evaluation on bounded scenes across sequence lengths (ATE, RPE$_t$, RPE$_r$; all $\downarrow$): TUM-Dynamic~\citep{sturm2012benchmark} and ScanNet~\citep{dai2017scannet}, both containing dynamic objects.
\best{Best} and \second{second-best} among reported methods are highlighted.
}
\label{tab:pose_indoor}
\renewcommand{\arraystretch}{1.0}
\setlength{\tabcolsep}{2.2pt} 
\footnotesize 

\begin{tabular}{l c ccc ccc}
\toprule
\multirow{2}{*}[-3pt]{Method} & \multirow{2}{*}[-3pt]{\makecell{Seq.\\Len.}}
 & \multicolumn{3}{c}{TUM-Dynamic} & \multicolumn{3}{c}{ScanNet} \\
\cmidrule(lr){3-5} \cmidrule(lr){6-8}
 & & ATE & RPE$_t$ & RPE$_r$ & ATE & RPE$_t$ & RPE$_r$ \\
\midrule
StreamVGGT~\citep{zhuo2026streamvggt}     & \multirow{5}{*}{100} & 0.017 & \best{0.009} & \second{0.261} & \best{0.055} & \best{0.021} & \best{0.728} \\
Evict3R$^\dagger$~\citep{mahdi2025evict3r} &  & 0.017 & \second{0.010} & \best{0.259} & 0.060 & \second{0.022} & \second{0.809} \\
InfiniteVGGT~\citep{yuan2026infinitevggt}  &  & 0.018 & \best{0.009} & 0.263 & \second{0.056} & 0.023 & 0.931 \\
OVGGT~\citep{lu2026ovggt}                &  & \second{0.014} & \best{0.009} & \second{0.261} & \second{0.056} & 0.023 & 0.872 \\
\textbf{Ours}                              &  & \best{0.012} & \best{0.009} & 0.263 & \second{0.056} & 0.024 & 0.821 \\
\midrule
StreamVGGT~\citep{zhuo2026streamvggt}     & \multirow{5}{*}{800} & \multicolumn{6}{c}{OOM} \\
Evict3R$^\dagger$~\citep{mahdi2025evict3r} &  & 0.074 & \second{0.012} & 0.330 & 0.430 & 0.146 & 6.679 \\
InfiniteVGGT~\citep{yuan2026infinitevggt}  &  & 0.061 & 0.013 & 0.330 & 0.438 & \best{0.131} & \best{4.895} \\
OVGGT~\citep{lu2026ovggt}                  &  & \second{0.047} & \second{0.012} & \second{0.321} & \second{0.385} & 0.145 & 5.659 \\
\textbf{Ours}                              &  & \best{0.037} & \best{0.011} & \best{0.305} & \best{0.371} & \second{0.137} & \second{5.015} \\
\midrule
StreamVGGT~\citep{zhuo2026streamvggt}     & \multirow{5}{*}{1000} & \multicolumn{6}{c}{OOM} \\
Evict3R$^\dagger$~\citep{mahdi2025evict3r} &  & 0.083 & \second{0.017} & 0.415 & 0.491 & 0.168 & 7.667 \\
InfiniteVGGT~\citep{yuan2026infinitevggt}  &  & 0.066 & \best{0.015} & \second{0.358} & 0.478 & \best{0.129} & \best{4.873} \\
OVGGT~\citep{lu2026ovggt}                  &  & \second{0.058} & 0.018 & 0.419 & \second{0.427} & 0.163 & 6.292 \\
\textbf{Ours}                              &  & \best{0.042} & \best{0.015} & \best{0.334} & \best{0.405} & \second{0.148} & \second{5.112} \\
\bottomrule
\end{tabular}
\end{wtable}

\begin{wtable}[t]
\centering
\caption{\textbf{Camera pose evaluation on the proposed BLS-20K benchmark} (\cref{sec:bls10k}), split by domain and reported at prefixes of 2{,}000 and 20{,}000 frames.
Metrics include ATE, RPE$_t$, and RPE$_r$ (all $\downarrow$).
\best{Best} and \second{second-best} among reported methods are highlighted.
}
\label{tab:bls20k_pose}
\renewcommand{\arraystretch}{1.0}
\setlength{\tabcolsep}{4.5pt}
\footnotesize
\resizebox{\linewidth}{!}{%
\begin{tabular}{l c  ccc ccc ccc ccc}
\toprule
\multirow{2}{*}[-3pt]{Method} & \multirow{2}{*}[-3pt]{\makecell{Seq.\\Len.}}
& \multicolumn{3}{c}{Object} & \multicolumn{3}{c}{Indoor} & \multicolumn{3}{c}{Outdoor} & \multicolumn{3}{c}{Overall} \\
\cmidrule(lr){3-5} \cmidrule(lr){6-8} \cmidrule(lr){9-11} \cmidrule(lr){12-14}
& & ATE & RPE$_t$ & RPE$_r$ & ATE & RPE$_t$ & RPE$_r$ & ATE & RPE$_t$ & RPE$_r$ & ATE & RPE$_t$ & RPE$_r$ \\
\midrule
StreamVGGT~\citep{zhuo2026streamvggt}  & \multirow{4}{*}{2{,}000} & \multicolumn{12}{c}{OOM} \\
TTT3R~\citep{chen2025ttt3r}             & & 0.201 & \best{0.012} & \second{1.084} & 0.816 & \best{0.030} & \second{0.584} & 0.449 & \second{0.020} & 0.277 & 0.489 & \best{0.020} & \second{0.648} \\
OVGGT~\citep{lu2026ovggt}               & & \second{0.072} & 0.018 & 1.109 & \second{0.315} & 0.107 & 2.471 & \second{0.138} & 0.026 & \second{0.237} & \second{0.175} & 0.050 & 1.273 \\
\textbf{Ours}                           & & \best{0.037} & \second{0.017} & \best{0.921} & \best{0.189} & \second{0.041} & \best{0.372} & \best{0.069} & \best{0.016} & \best{0.167} & \best{0.098} & \second{0.024} & \best{0.487} \\
\midrule
StreamVGGT~\citep{zhuo2026streamvggt}  & \multirow{4}{*}{20{,}000} & \multicolumn{12}{c}{OOM} \\
TTT3R~\citep{chen2025ttt3r}             & & 0.503 & \best{0.002} & \best{0.904} & 1.133 & \best{0.007} & \best{0.573} & 0.699 & \best{0.005} & \best{0.074} & 0.779 & \best{0.005} & \best{0.517} \\
OVGGT~\citep{lu2026ovggt}               & & \second{0.220} & 0.068 & 6.536 & \second{0.328} & 0.076 & 1.236 & \second{0.238} & 0.042 & 0.292 & \second{0.262} & 0.062 & 2.688 \\
\textbf{Ours}                           & & \best{0.046} & \second{0.018} & \second{1.263} & \best{0.234} & \second{0.048} & \second{0.615} & \best{0.086} & \second{0.009} & \best{0.074} & \best{0.122} & \second{0.025} & \second{0.650} \\
\bottomrule
\end{tabular}%
}
\end{wtable}

\subsubsection{Street-Level Ultra-Long Sequences}
\label{sec:exp:pose_street}

We assess LHOB on kilometer-scale driving trajectories: the KITTI Odometry benchmark~\citep{geiger2012kitti}.
ATE is computed with \textit{evo} after a Sim(3) alignment with scale correction, the monocular-fair setting for scale-ambiguous predictions; RPE$_t$ and RPE$_r$ are measured at a one-frame interval.
\Cref{tab:pose_street} compares against the chunk-stitching systems VGGT-Long and DA3-Streaming, and additionally records whether each method performs loop closure along with its peak VRAM.
Under the unified configuration, the backend attains a mean KITTI ATE of $32.096$\,m with RPE$_t$ of $0.476$ and RPE$_r$ of $0.234$; it surpasses both offline chunk-stitching baselines on RPE$_r$ while running at a lower peak VRAM ($12.94$\,GB) than either VGGT-Long or DA3-Streaming.
The decoupled Gaussian seam smoothing is decisive for the relative metrics, removing the per-chunk seam discontinuities that otherwise dominate RPE (\cref{sec:backend}).
The residual absolute ATE gap to DA3-Streaming reflects a backbone-capacity difference (DA3-Streaming relies on a far heavier giant backbone) rather than a limitation of the stitching backend.

\begin{wtable}[t]
\centering
\caption{Street-level camera pose on the KITTI Odometry benchmark~\citep{geiger2012kitti}. Mean ATE (m), RPE$_t$ (m), and RPE$_r$ (deg) use an evo Sim(3) alignment with scale correction at a one-frame delta. Loop indicates whether the method performs loop closure. Per-frame Streaming indicates whether the method processes the video causally frame-by-frame rather than in offline chunks. VRAM is the peak footprint in GB on the same KITTI sequence.
}
\label{tab:pose_street}
\renewcommand{\arraystretch}{1.0}
\setlength{\tabcolsep}{5pt}
\footnotesize
\begin{tabular}{l c c ccc c c}
\toprule
\multirow{2}{*}[-3pt]{Method} & \multirow{2}{*}[-3pt]{Loop} & \multirow{2}{*}[-3pt]{\shortstack{Per-frame\\Streaming}} & \multicolumn{3}{c}{KITTI Odometry} & & \multirow{2}{*}[-3pt]{VRAM} \\
\cmidrule(lr){4-6} 
 & & & ATE & RPE$_t$ & RPE$_r$ & & \\
\midrule
TTT3R~\citep{chen2025ttt3r} & $\times$ & \checkmark & 179.834 & 3.524 & 4.034 & & \best{5.66} \\
InfiniteVGGT~\citep{yuan2026infinitevggt} & $\times$ & \checkmark & 206.578 & 19.467 & 9.396 & & 27.02 \\
\midrule
VGGT-Long~\citep{deng2026vggtlong} & \checkmark & $\times$ & \second{24.820} & 0.480 & 0.281 & & 13.88 \\
DA3-Streaming~\citep{lin2025depthanything3} & \checkmark & $\times$ & \best{20.063} & \best{0.374} & \second{0.248} & & 17.23 \\
\textbf{OVGGT++ (LHOB)} & \checkmark & \checkmark & 32.096 & \second{0.476} & \best{0.234} & & \second{12.94} \\
\bottomrule
\end{tabular}
\end{wtable}

\subsection{Inference Efficiency}
\label{sec:exp:efficiency}
\begin{figure}[t]
  \centering
  \includegraphics[width=0.95\linewidth]{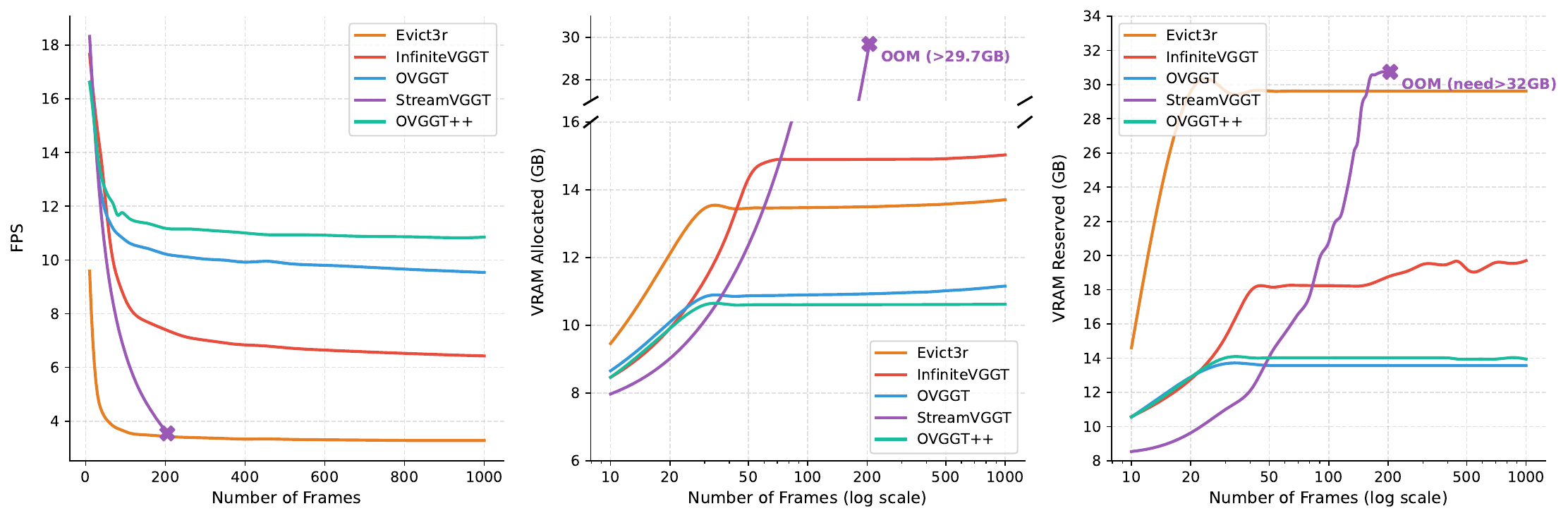}
  \caption{\textbf{Efficiency comparison.}
  FPS and peak VRAM (allocated and reserved) versus sequence length on the 7-Scenes~\citep{shotton2013scenes} configuration.
  \model{} realizes truly $O(1)$ constant-cost inference per frame.}
  \label{fig:efficiency}
\end{figure}

\Cref{fig:efficiency} profiles FPS and peak VRAM (allocated and reserved) against sequence length on the 7-Scenes configuration.
Because the \model{} cache is bounded to a fixed budget, its per-step attention cost is constant in sequence length, in contrast to StreamVGGT whose per-step cost grows with the accumulated cache until it triggers out-of-memory beyond ${\sim}200$ frames.
Crucially, \model{} scores tokens from quantities already computed in the forward pass and therefore retains full FlashAttention~\citep{dao2022flashattention,dao2024flashattention2} compatibility, whereas eviction schemes that materialize attention maps forfeit the fused kernel and inflate reserved memory.
The frame-level anchor maintenance adds only one cached signature per frame and one greedy re-selection per retirement event, so anchor maintenance introduces no measurable overhead on top of token-level eviction; under the $600$K unified configuration the front-end sustains about $10.8$ FPS at $518{\times}392$ on indoor sequences with a bounded cache at every length.
The full backend processes kilometer-scale KITTI streams at $4.86$ FPS end to end within a $12.94$\,GB peak VRAM envelope, with a lower peak footprint than VGGT-Long ($13.88$\,GB) and DA3-Streaming ($17.23$\,GB).

\subsection{Ablation Studies}
\label{sec:ablation}
All ablations run the full evaluation protocol on four distinct setups chosen to span the dataset and horizon axes: 7-Scenes at $500$ frames (stride $2$) and at $1{,}000$ frames (stride $1$), and NRGBD at $150$ frames (the stride-2 setting in which every scene contributes exactly $150$ frames, yielding equal-length sequences) and at $300$ frames.
Unless stated otherwise, the configuration is the unified $600$K setting of \cref{sec:exp}.

\subsubsection{Component Analysis}
\label{sec:ablation:component}
\Cref{tab:abl_component} disables one mechanism of the front-end at a time.
Three observations stand out.
First, the combination is necessary on real handheld video: removing SSTC roughly doubles the 7-Scenes error ($0.019$ to $0.040$ at $500$ frames), while removing FCRA costs accuracy at every cell but the stride-1 one, where it ties, which confirms that complete anchor references and token-level diversity are complementary rather than redundant.
Second, the anchor set must be selected for coverage and kept stable: choosing anchors at random collapses accuracy by a factor of three to six, the strongest effect in the table, and making all slots dynamic (no pin) is consistently worse than the full model.
Third, the table reveals a dataset dichotomy that persists across subsequent ablations: the dynamic allocation, the recent deferral, and the scatter zone all help on the real, exploratory 7-Scenes trajectories while their removal helps on the smooth, synthetic NRGBD sequences, whose nearly redundant consecutive frames favor a purely static, anchor-dominated cache.
Removing the recent deferral, for instance, degrades 7-Scenes by up to a factor of two ($0.022$ to $0.039$ at $1{,}000$ frames) yet yields the best NRGBD-150 entry in the table.
The unified configuration accepts a small concession on synthetic scenes in exchange for the best or near-best accuracy on real video, and the drop policy for displaced anchors is retained as the default: it outperforms demotion at 7S-500 and NR-300 and trails it by only $0.001$ in the other two cells.

\begin{wtable}[t]
\centering
\caption{\textbf{Component analysis.}
Reconstruction accuracy (Acc $\downarrow$, mean) when disabling one mechanism at a time from the full \model{} front-end at the unified 600K budget.
7S and NR denote 7-Scenes and NRGBD; the numeral is the sequence length (7S-1000 at stride 1).
\best{Best} per column.}
\label{tab:abl_component}
\renewcommand{\arraystretch}{1.0}
\setlength{\tabcolsep}{5pt}
\footnotesize
{%
\begin{tabular}{l cc cc}
\toprule
Configuration & 7S-500 & 7S-1000 & NR-150 & NR-300 \\
\midrule
\textbf{Ours (full)}              & \best{0.019} & 0.022 & 0.021 & 0.027 \\
\midrule
w/o dynamic allocation (static anchors) & 0.022 & 0.022 & 0.018 & 0.024 \\
w/o temporal pin (fully dynamic)        & 0.025 & 0.024 & 0.024 & 0.034 \\
w/o displaced drop (demote instead)     & 0.022 & \best{0.021} & 0.020 & 0.030 \\
w/o recent deferral                     & 0.032 & 0.039 & \best{0.017} & \best{0.023} \\
w/o SSTC (anchor zone only)             & 0.040 & 0.044 & 0.018 & \best{0.023} \\
w/o FCRA (SSTC only)                    & 0.024 & 0.022 & 0.029 & 0.039 \\
random anchor selection                 & 0.104 & 0.121 & 0.047 & 0.096 \\
\bottomrule
\end{tabular}%
}
\end{wtable}

\begin{wtable}[t]
\centering
\caption{\textbf{Static-to-dynamic anchor interpolation.}
Reconstruction accuracy (Acc $\downarrow$, mean) as the temporal pin $K$ sweeps from the fully dynamic limit ($K{=}1$) to the fully static anchor set, at 600K ($A{=}18$) and 200K ($A{=}6$) total budget.
$D=A-K$ is the number of dynamic slots; the mean rank aggregates Acc, Comp, and NC ranks over the four cells.
\best{Best} per column within each budget group.}
\label{tab:abl_pin}
\renewcommand{\arraystretch}{0.95}
\setlength{\tabcolsep}{4pt}
\footnotesize
{%
\begin{tabular}{l c cc cc c}
\toprule
Pin $K$ ($D$) & Budget & 7S-500 & 7S-1000 & NR-150 & NR-300 & \makecell{Mean\\rank} \\
\midrule
1 ($D{=}17$, fully dynamic) & \multirow{6}{*}{600K} & 0.025 & 0.024 & 0.024 & 0.034 & 4.33 \\
5 ($D{=}13$)   &  & 0.024 & 0.022 & 0.024 & 0.034 & 4.17 \\
9 ($D{=}9$)    &  & 0.022 & \best{0.020} & 0.021 & 0.031 & 3.33 \\
$\mathbf{14}$ ($D{=}4$, Ours) &  & \best{0.019} & 0.022 & 0.021 & 0.027 & \best{2.58} \\
17 ($D{=}1$)   &  & 0.021 & 0.021 & 0.019 & 0.027 & 3.12 \\
18 ($D{=}0$, fully static) &  & 0.022 & 0.022 & \best{0.018} & \best{0.024} & 3.46 \\
\midrule
1 ($D{=}5$, fully dynamic) & \multirow{4}{*}{200K} & 0.040 & 0.037 & 0.031 & 0.059 & 2.71 \\
$\mathbf{3}$ ($D{=}3$) &  & \best{0.037} & \best{0.036} & 0.030 & 0.057 & \best{2.08} \\
5 ($D{=}1$)    &  & 0.038 & 0.046 & 0.028 & 0.052 & 2.42 \\
6 ($D{=}0$, fully static) &  & 0.045 & 0.044 & \best{0.023} & \best{0.042} & 2.79 \\
\bottomrule
\end{tabular}%
}
\end{wtable}

\subsubsection{Static-to-Dynamic Anchor Interpolation}
\label{sec:ablation:stability}
The temporal anchor pin turns the composition of the anchor set into a continuous design axis, which \cref{tab:abl_pin} sweeps from fully dynamic ($K{=}1$, where every slot is re-selected as the stream evolves) to fully static ($K{=}A$, the bootstrap set frozen forever).
Neither extreme wins.
Full churn destabilizes the coordinate references and is dominated at every cell, while the fully static set is best only on NRGBD, whose smooth trajectories never need new anchors.
In between, the optimum sits close to the static end at both budgets: $K{=}14$ of $A{=}18$ at $600$K, which gives the best 7S-500 accuracy and the best mean rank, and $K{=}3$ of $A{=}6$ at $200$K; on the long stride-1 cell at $600$K the response is flatter, with $K{=}9$ to $K{=}17$ within $0.002$ of each other.
The quantity that transfers across budgets is the number of dynamic slots $D{=}A{-}K$, about four in both sweeps, rather than the pinned fraction, which differs by a factor of $1.6$ between the two optima.
A single dynamic slot is fragile, as the $200$K sweep shows at $D{=}1$, where one slot absorbs all the churn and the long stride-1 cell collapses to $0.046$.
We therefore fix the rule $K{=}\max(1,\,A{-}4)$, which reproduces the optimum at both budgets and needs no per-dataset tuning.

\subsubsection{Cache Budget and Anchor-to-Scatter Ratio}
\label{sec:ablation:ratio}
\Cref{tab:abl_ratio} sweeps the full grid of six total budgets and six anchor-to-scatter ratios.
On 7-Scenes the surface has a broad plateau: from $400$K upward the $3{:}1$ and $2{:}1$ splits are within $0.002$ of each other and of the per-row optimum, and at $600$K the $3{:}1$ split reaches the best accuracy in the grid ($0.019$), while the two extremes fail in complementary ways, the pure anchor zone saturating near $0.040$ and the pure scatter zone at $0.024$.
On NRGBD the picture inverts: from $300$K upward the pure anchor zone dominates every mixed split, which restates the dataset dichotomy of the component analysis at the budget level.
At the $100$K end the anchor zone and the deferred tail alone exhaust the layer budget, the scatter zone collapses to zero, and the ratio axis degenerates, so the $1{:}0$ and $3{:}1$ columns coincide and the optimum slides toward scatter-heavy splits, which are the only configurations that still retain any history.
Two practical points follow.
The unified $600$K $3{:}1$ configuration sits on the plateau and is the best single setting across the four scenarios, and $500$K $3{:}1$ is an efficiency operating point that stays within $0.003$ of the best accuracy while using $17\%$ less cache memory, which we recommend for deployments under tighter VRAM.
\begin{wtable}[t]
\centering
\caption{\textbf{Cache budget and anchor-to-scatter ratio.}
Reconstruction accuracy (Acc $\downarrow$, mean) over the full grid of total budgets $B_{\mathrm{FCRA}}{+}B_{\mathrm{SSTC}}$ and budget ratios, on 7-Scenes at 500 frames (left) and NRGBD at 300 frames (right).
The ratio $1{:}0$ is a pure anchor zone and $0{:}1$ is pure token-level SSTC.
\best{Best} per row.
At 100K the anchor zone and the deferred tail already exhaust the layer budget, which collapses the ratio axis ($1{:}0$ and $3{:}1$ coincide).}
\label{tab:abl_ratio}
\renewcommand{\arraystretch}{0.95}
\setlength{\tabcolsep}{4.5pt}
\footnotesize
{%
\begin{tabular}{l cccccc c cccccc}
\toprule
 & \multicolumn{6}{c}{7-Scenes 500 (Acc $\downarrow$)} & & \multicolumn{6}{c}{NRGBD 300 (Acc $\downarrow$)} \\
\cmidrule(lr){2-7} \cmidrule(lr){9-14}
Budget & $1{:}0$ & $3{:}1$ & $2{:}1$ & $1{:}1$ & $1{:}3$ & $0{:}1$
 & & $1{:}0$ & $3{:}1$ & $2{:}1$ & $1{:}1$ & $1{:}3$ & $0{:}1$ \\
\midrule
100K & 0.070 & 0.070 & 0.091 & 0.058 & \best{0.048} & 0.057
 & & 0.068 & 0.068 & 0.081 & 0.082 & 0.064 & \best{0.038} \\
200K & 0.049 & 0.039 & 0.040 & 0.038 & 0.033 & \best{0.030}
 & & 0.049 & 0.054 & 0.057 & 0.061 & 0.056 & \best{0.037} \\
300K & 0.050 & 0.031 & 0.029 & 0.028 & 0.028 & \best{0.025}
 & & \best{0.032} & 0.042 & 0.044 & 0.045 & 0.045 & 0.036 \\
400K & 0.041 & 0.025 & 0.025 & 0.025 & 0.026 & \best{0.024}
 & & \best{0.028} & 0.035 & 0.038 & 0.040 & 0.044 & 0.036 \\
500K & 0.040 & \best{0.022} & \best{0.022} & 0.023 & 0.026 & 0.024
 & & \best{0.026} & 0.032 & 0.033 & 0.037 & 0.042 & 0.038 \\
600K & 0.040 & \best{0.019} & 0.021 & 0.022 & 0.025 & 0.024
 & & \best{0.023} & 0.027 & 0.031 & 0.035 & 0.042 & 0.039 \\
\bottomrule
\end{tabular}%
}
\end{wtable}

\subsubsection{Scoring Strategies}
\label{sec:ablation:scoring}
A central design choice in SSTC is scoring current-frame tokens by their FFN-residual magnitude.
We compare four strategies that share the identical caching pipeline and differ only in the current-frame scoring criterion: (i)~random eviction; (ii)~attention weight, which materializes the full $N{\times}N$ attention matrix;  (iii)~the $\mathbf{q}\!\cdot\!\mathbf{k}$ dot product; and (iv)~the FFN residual.
Except for the attention weight baseline, all other strategies preserve FlashAttention compatibility, and the comparison is evaluated under a fixed 600K budget.
As \cref{tab:abl_scoring} shows, FFN-residual scoring tracks the FlashAttention-incompatible attention oracle closely and often surpasses it, winning the majority of the columns outright and placing second in the rest.
Furthermore, it clearly outperforms the random and $\mathbf{q}\!\cdot\!\mathbf{k}$ alternatives, which are blind to how strongly the network actually activates each token.
The FFN residual thus recovers nearly all of the benefit of the attention oracle at zero extra cost, since it is a by-product of the forward pass, which is what makes SSTC deployable inside fused-kernel pipelines.
\begin{wtable}[t]
\centering
\caption{\textbf{Scoring-strategy comparison (3D reconstruction).}
Accuracy and Chamfer Distance on 7-Scenes~\citep{shotton2013scenes} and NRGBD~\citep{azinovic2022neural} at 300 and 500 frames under an identical 600K budget, where all strategies share the hybrid scoring framework and differ only in the current-frame criterion.
FA: FlashAttention-compatible.
\best{Best} and \second{second-best} highlighted.}
\label{tab:abl_scoring}
\renewcommand{\arraystretch}{0.95}
\setlength{\tabcolsep}{8pt}
\footnotesize
{%
\begin{tabular}{c l c cccc cccc}
\toprule
Seq. & & & \multicolumn{4}{c}{7-Scenes} & \multicolumn{4}{c}{NRGBD} \\
\cmidrule(lr){4-7} \cmidrule(lr){8-11}
Len. & Strategy & FA & \multicolumn{2}{c}{Acc $\downarrow$} & \multicolumn{2}{c}{Comp $\downarrow$} & \multicolumn{2}{c}{Acc $\downarrow$} & \multicolumn{2}{c}{Comp $\downarrow$} \\
\cmidrule(lr){4-5} \cmidrule(lr){6-7} \cmidrule(lr){8-9} \cmidrule(lr){10-11}
 & & & Mean & Med. & Mean & Med. & Mean & Med. & Mean & Med. \\
\midrule
\multirow{4}{*}{300} & Random        & \checkmark & 0.106 & 0.064 & 0.045 & 0.012 & 0.109 & 0.067 & 0.040 & 0.006 \\ \cmidrule(lr){2-11}
    & Attention     & $\times$   & \best{0.020} & \best{0.007} & \second{0.020} & 0.004 & \second{0.029} & \second{0.020} & \second{0.014} & 0.004 \\
    & Q$\cdot$K dot & \checkmark & \second{0.022} & \second{0.008} & \second{0.020} & 0.004 & 0.031 & 0.021 & 0.015 & 0.004 \\
    & FFN (Ours)    & \checkmark & \best{0.020} & \best{0.007} & \best{0.018} & 0.004 & \best{0.027} & \best{0.017} & \best{0.013} & 0.004 \\
\midrule
\multirow{4}{*}{500} & Random        & \checkmark & 0.104 & 0.048 & 0.039 & 0.006 & 0.153 & 0.115 & 0.054 & 0.008 \\ \cmidrule(lr){2-11}
    & Attention     & $\times$   & \best{0.019} & \best{0.006} & \second{0.019} & 0.003 & \second{0.039} & \best{0.015} & \second{0.023} & \best{0.004} \\
    & Q$\cdot$K dot & \checkmark & \second{0.021} & \second{0.007} & \second{0.019} & 0.003 & 0.044 & 0.028 & 0.024 & \second{0.005} \\
    & FFN (Ours)    & \checkmark & \best{0.019} & \best{0.006} & \best{0.018} & 0.003 & \best{0.037} & \second{0.024} & \best{0.020} & \best{0.004} \\
\bottomrule
\end{tabular}
}
\end{wtable}

\subsubsection{Hyper-Parameter Sensitivity}
\label{sec:ablation:smoothing}
\Cref{tab:abl_hybrid} varies the SSTC coefficient under the full configuration: the balance $\beta$ between current-frame activation and historical key-vector diversity.
The response is nearly flat, with accuracy varying by at most $0.004$ over the swept range on either cell and showing a mild preference for lower values; therefore, the mechanism is robust to this choice and we keep the default $\beta{=}0.3$.
The flatness also indicates that the gains of the preceding studies come from the retention structure itself rather than from hyper-parameter tuning.
\begin{table}[t]
\centering
\caption{\textbf{Hybrid scoring balance $\beta$.}
Reconstruction on 7-Scenes at 500 frames and NRGBD at 300 frames under the full \model{} configuration.
The response is nearly flat with a mild preference for low values; we keep the default $\beta{=}0.3$.}
\label{tab:abl_hybrid}
\renewcommand{\arraystretch}{0.95}
\setlength{\tabcolsep}{4.5pt}
\footnotesize
{%
\begin{tabular}{l ccc ccc}
\toprule
 & \multicolumn{3}{c}{7-Scenes 500} & \multicolumn{3}{c}{NRGBD 300} \\
\cmidrule(lr){2-4} \cmidrule(lr){5-7}
$\beta$ & Acc $\downarrow$ & Comp $\downarrow$ & NC $\uparrow$
        & Acc $\downarrow$ & Comp $\downarrow$ & NC $\uparrow$ \\
\midrule
0.1            & \second{0.020} & \second{0.018} & \best{0.562} & \best{0.027} & \best{0.013} & \best{0.665} \\
$\mathbf{0.3}$ (default) & \best{0.019} & \second{0.018} & \best{0.562} & \best{0.027} & \best{0.013} & 0.659 \\
0.5            & \second{0.020} & \best{0.017} & \second{0.561} & \second{0.028} & \best{0.013} & 0.660 \\
0.7            & 0.022 & \second{0.018} & \best{0.562} & 0.030 & \second{0.014} & 0.660 \\
0.9            & 0.023 & \best{0.017} & \best{0.562} & 0.031 & \second{0.014} & \second{0.661} \\
\bottomrule
\end{tabular}%
}
\end{table}

\subsubsection{Comparison with the Full-Cache Baseline}
\label{sec:ablation:fullcache}
\begin{figure}[t]
  \centering
  \includegraphics[width=0.95\linewidth]{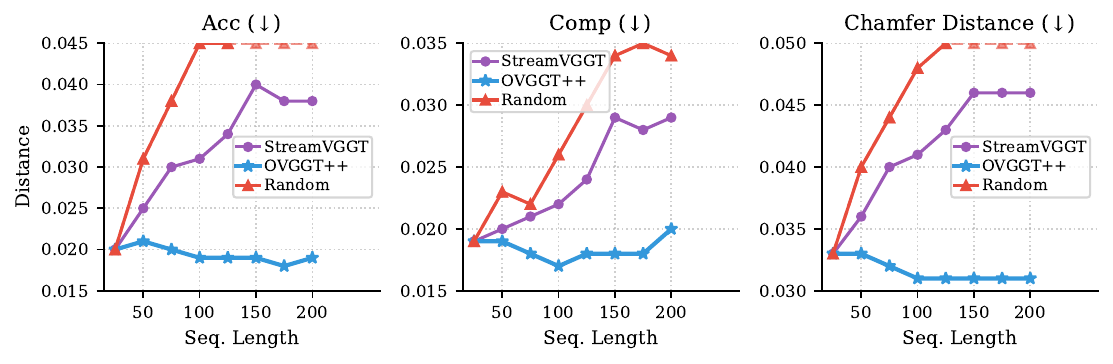}
  \caption{\textbf{Reconstruction quality vs.\ sequence length on 7-Scenes~\citep{shotton2013scenes}.}
  Mean Accuracy, Completeness, and Chamfer Distance from 25 to 200 frames for the full-cache StreamVGGT, random eviction under the same budget, and our selective retention.
  }
  \label{fig:drift_trend}
\end{figure}

To clarify how \model{} relates to its full-cache reference, we compare against StreamVGGT (full cache) and a random-eviction baseline under the same total budget on 7-Scenes from $25$ to $200$ frames (StreamVGGT's out-of-memory limit), as shown in \cref{fig:drift_trend}.
StreamVGGT's error grows monotonically with sequence length as redundant tokens dilute attention, random eviction diverges rapidly, and the selective front-end maintains the lowest and most stable error, which confirms that retaining the entire cache is not an accuracy upper bound and that the advantage arises from which tokens are retained.
The indoor comparison of \cref{tab:indoor}, where \model{} at $500$ frames roughly halves the error of the purely token-level baselines, extends the same conclusion to horizons the full cache cannot reach at all.

\subsubsection{LHOB Component Ablation}
\label{sec:ablation:lhob}
\Cref{tab:abl_lhob} dissects the backend on KITTI Odometry by disabling one stage at a time: loop closure, seam smoothing, the robust weighting of the similarity fit, and the decoupled scale constraint.
The results confirm our design intuitions.
Seam smoothing dominates the relative metrics by removing per-chunk discontinuities; without it, RPE$_t$ degrades severely.
Loop closure governs the absolute trajectory error on revisiting routes, effectively reducing ATE from $48.90$ to $32.10$.
The decoupled scale constraint is critical for global consistency, as removing it leads to catastrophic cumulative drift (ATE $>200$\,m).
Finally, replacing the robust weighting with a plain Umeyama fit results in only a marginal difference in ATE and local rotation precision (RPE$_r$), but incurs a noticeable loss in local translation precision (RPE$_t$ increases from $0.476$ to $0.501$), demonstrating its necessity for mitigating the impact of dynamic traffic on local scale estimation.

\begin{table}[t]
\centering

\caption{\textbf{LHOB component ablation.}
Street-level pose on the KITTI Odometry benchmark~\citep{geiger2012kitti} when disabling one backend stage at a time.
}
\label{tab:abl_lhob}
\renewcommand{\arraystretch}{0.95}
\setlength{\tabcolsep}{1pt}
\footnotesize
{%
\begin{tabular}{l ccc}
\toprule
Configuration & ATE $\downarrow$ & RPE$_t$ $\downarrow$ & RPE$_r$ $\downarrow$ \\
\midrule
\textbf{Full backend}                        & 32.10 & 0.476 & 0.234 \\
w/o loop closure                             & 48.90 & 0.474 & 0.234 \\
w/o seam smoothing                           & 37.48 & 10.847 & 0.435 \\
w/o robust weighting (plain Umeyama fit)     & 30.33 & 0.501 & 0.230 \\
w/o decoupled scale constraint               & 207.19 & 1.671 & 0.232 \\
\bottomrule
\end{tabular}%
}
\end{table}

\section{Discussion}
\label{sec:discussion}

\paragraph{Limitations.}
Although \model{} operates within a fixed resource envelope, its front-end inherits the fundamental limitation of single-pass causal pipelines: geometric errors accumulate monotonically and cannot be corrected within one forward pass, because no mechanism revisits past predictions and each frame references only a bounded subset of prior context.
LHOB targets this drift for street-scale trajectories, redistributing accumulated error through loop closure and a Sim(3) pose graph and removing per-chunk seam discontinuities with decoupled Gaussian smoothing, yet it corrects at the trajectory level only: the geometry of each chunk remains bounded by the forward-only flow of information.
A second limitation is that the best retention policy is not fully dataset-independent.
Our ablations expose a consistent dichotomy in which the dynamic anchor slots, the recent deferral, and the scatter zone all help on real exploratory footage while a static, anchor-dominated cache is preferable on smooth synthetic trajectories, so the unified configuration concedes a small margin on the latter regime; a deployment that knows its input regime can move along the pin and ratio axes accordingly.

\paragraph{Future work.}
A first direction is coupling loop closure with anchor maintenance: a confirmed loop indicates that the current view revisits anchored geometry, so refreshing the pinned set at that moment could combine the stability of long-lived anchors with the freshness of recently observed structure.
A second is making the retention policy adaptive: the number of dynamic slots and the anchor-to-scatter ratio are the two axes along which the real-versus-synthetic dichotomy expresses itself, and a lightweight online statistic of stream redundancy, for example the signature distance between consecutive frames, could steer both without human input.
The frame signature also invites richer variants, for example depth-aware or pose-aware signatures that capture geometric rather than purely feature-space diversity.
At the system level, bringing lightweight error correction inside the front-end, so that past predictions can be revised without waiting for chunk boundaries, would narrow the remaining gap between instantaneous streaming and chunk-wise consistency.
Finally, BLS-20K provides a controlled testbed for measuring how well future streaming methods preserve stability over bounded long horizons.

\section{Conclusion}
\label{sec:conclusion}

We presented \model{}, a training-free framework that enables streaming 3D reconstruction from arbitrarily long video under constant memory and compute.
\model{} couples two complementary retention mechanisms: Self-Selective Token Caching compresses the KV cache at the token level by scoring geometric salience with FFN-residual magnitudes, while the Frame-Coherent Retention Anchor preserves a small set of complete anchor frames, whose temporally earliest members stay pinned as the coordinate core while a few dynamic slots follow the stream's viewpoint coverage, so that the anchored geometry remains stable without freezing.
To scale from bounded scenes to street-level trajectories, a long-horizon optimization backend stitches the constant-cost chunk predictions through robust similarity alignment, loop closure, and decoupled seam smoothing, correcting the drift a purely causal front-end cannot.
We further introduced BLS-20K, a benchmark of bounded long sequences for measuring long-horizon inference stability.
More broadly, \model{} reframes streaming cache management from a visual-geometric perspective, exploiting the spatial coherence of geometric patch tokens, the shared metric coordinate frame, and the frame-level organization of the cache that distinguish them from linguistic tokens, while remaining entirely training-free.

\printbibliography

\end{document}